%% file: main.tex
\documentclass[letterpaper]{article} 
\usepackage{aaai2027}  
\usepackage[hyphens]{url}  
\usepackage{graphicx} 
\usepackage{natbib}  
\usepackage{caption} 
\usepackage{algorithm}
\usepackage{algorithmic}
\usepackage{amsmath}
\usepackage{amssymb}
\usepackage{amsthm}
\newtheorem{theorem}{Theorem}

\newtheorem{proposition}[theorem]{Proposition}
\usepackage{multirow}
\usepackage{graphicx}
\usepackage{subcaption}
\usepackage{colortbl}
\usepackage{xcolor}
\usepackage{booktabs}
\usepackage{array}
\usepackage{makecell}
\usepackage{enumitem}
\usepackage{overpic}
\usepackage{placeins}

\usepackage{newfloat}
\usepackage{listings}
\DeclareCaptionStyle{ruled}{labelfont=normalfont,labelsep=colon,strut=off} 
\floatstyle{ruled}
\newfloat{listing}{tb}{lst}{}
\floatname{listing}{Listing}

\title{FlowForce: Hand Contact Force Estimation from Surface Electromyography via Conditional Flow Matching}
\author{
    Han Xu\textsuperscript{\rm 2},
    Yu Zhu\textsuperscript{\rm 1}\footnote{ Corresponding Author}
}
\affiliations{
    \textsuperscript{\rm 1}Shanghai Artificial Intelligence Laboratory\\
    \textsuperscript{\rm 2}University of Chinese Academy of Sciences\\
    xuhan812@gmail.com, zhuyu@pjlab.org.cn
}

\begin{document}
\captionsetup{labelsep=period}

\maketitle

\input{sections/0_abstract}
\input{sections/1_intro}

\input{sections/2_related}

\input{sections/3_method}

\input{sections/4_Experiments}
\input{sections/5_conclusion}

\section*{Acknowledgments}
This work was supported by the National Natural Science Foundation of China under Grant No. 62606257 and Shanghai Artificial Intelligence Laboratory.

\bibliography{aaai2027}
\clearpage
\input{./sections/supplementary}

\end{document}

%% file: sections/0_abstract.tex
\begin{abstract}
Hand contact force is fundamental to grasping and manipulation, and its estimation supports prosthetic control, immersive interaction, and robot learning. 
Forearm surface electromyography (sEMG) offers a non-invasive alternative to instrumented gloves and force plates. 
However, surface electrodes record mixed motor-unit activity and only partially observe the physiological state that generates force. 
Thus, an sEMG observation can be compatible with multiple per-region force outcomes, whereas existing deterministic regressors return only a single estimate.
To address this, we present \textbf{FlowForce}, a conditional flow-matching framework that jointly trains an sEMG encoder and a velocity field for stochastic force estimation. 
A locally consistent mean-velocity head retains stochastic sampling while reducing each prediction to a single forward pass.
Across three public benchmarks spanning 8 to 64 sEMG channels, FlowForce outperforms all evaluated sEMG-only baselines in both point accuracy and probabilistic scoring. 
The improvement extends to cross-subject and cross-task transfer.
On the PiMForce benchmark, FlowForce also surpasses the camera-assisted baseline under the standard evaluation protocol.
Per-region analysis further shows that gains concentrate at palm regions, where forearm muscle activation is especially spatially mixed in surface recordings.
Overall, learning force distributions better accommodates the variability of sEMG-to-force mapping while maintaining point accuracy and inference speed. 
Code is available at \url{https://github.com/QIFENGA/FlowForce}.

\end{abstract}

%% file: sections/1_intro.tex
\section{Introduction}

Hand contact forces govern grasping and manipulation, and estimating them is important for prosthesis control~\cite{jiang2008extracting,castellini2009surface}, force-aware VR/AR interaction~\cite{zhang2022force}, and robot learning from human demonstrations~\cite{forceband2026}. Direct measurement typically requires instrumented gloves or force plates that constrain natural hand motion~\cite{sundaram2019learning}. Forearm surface electromyography (sEMG), which records muscle electrical activity non-invasively through skin-surface electrodes~\cite{de1997use,farina2014extraction}, offers a wearable alternative that preserves unconstrained interaction.

However, the mapping from sEMG to force is inherently ambiguous. Contact force depends on motor-unit recruitment and discharge rates~\cite{enoka2017rate}, but each surface electrode records volume-conducted activity from many motor units simultaneously~\cite{farina2014extraction}. It cannot clearly isolate deeper muscles or those with overlapping territories~\cite{lieber1992architecture,hug2011can}. As a result, distinct motor-unit states that produce different forces can yield similar surface signals. Fatigue further shifts recruitment thresholds and alters spectral content within a session~\cite{staudenmann2010methodological}. Differences in muscle geometry and subcutaneous tissue introduce additional variation across subjects~\cite{scheme2011electromyogram}. Together, these factors mean that a given sEMG observation can be consistent with multiple force outcomes.

\begin{figure}[t]
\centering
\includegraphics[width=\columnwidth]{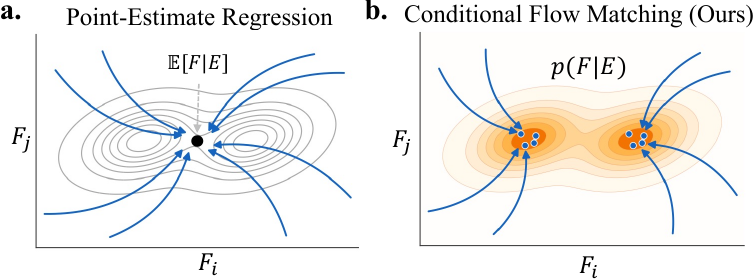}
\caption{Force estimation under conditional ambiguity. Here, $E$ denotes an sEMG observation, and $F$ denotes the force vector, illustrated by two regional components $F_i$ and $F_j$. \textbf{(a)}~Squared-error regression produces a single conditional-mean estimate $\mathbb{E}[F\mid E]$. \textbf{(b)}~Conditional flow matching learns a stochastic velocity field that transports noise toward the conditional force distribution.}
\label{fig:concept}
\end{figure}

Despite this ambiguity, existing sEMG-to-force methods typically formulate the task as deterministic regression and produce a single force vector for each input window~\cite{zhang2022force,pimforce2024}. In particular, under squared-error training, the population-optimal prediction of the force vector $F$ given an sEMG observation $E$ is the conditional mean $\mathbb{E}[F\mid E]$ (Figure~\ref{fig:concept}a)~\cite{bishop2006pattern}. When the conditional distribution is multimodal, this mean can fall between modes and correspond to no plausible force outcome. More generally, a single point estimate discards information about the dispersion of $p(F\mid E)$. It provides no indication of whether a given prediction is tightly constrained by the input or admits a wide range of plausible force outcomes.

To represent this conditional distribution, we formulate force estimation as conditional flow matching~\cite{lipmanflow}. A jointly trained sEMG encoder conditions a velocity field that transports Gaussian noise toward the conditional force distribution (Figure~\ref{fig:concept}b). We additionally train a mean-velocity head~\cite{geng2026mean} with a local consistency constraint, enabling force prediction in a single forward pass.

We evaluate FlowForce on three public benchmarks spanning 8 to 64 sEMG channels. It outperforms all evaluated sEMG-only baselines, with the improvement extending to cross-subject and cross-task transfer. On the PiMForce dataset~\cite{pimforce2024}, FlowForce reaches R$^2 = 87.31\%$ without using 3D hand pose, compared with R$^2 = 85.86\%$ for the camera-assisted baseline. Beyond point accuracy, its predictive samples yield lower Continuous Ranked Probability Score (CRPS) and Energy Score than sEMG-only baselines on all three datasets. Per-region analysis shows that gains are concentrated at palm regions, consistent with more spatially mixed muscle activation in surface recordings. Inference latency is 1.08\,ms per forward pass. These results suggest that modeling the conditional force distribution improves point accuracy while maintaining real-time latency.

Our main contributions are as follows:
\begin{itemize}[leftmargin=*, nosep]
\item We introduce FlowForce, a conditional flow-matching framework for single-step stochastic force estimation from sEMG. We derive its population-optimal velocity field and decompose the squared-error risk of its stochastic output.
\item On three benchmarks spanning 8 to 64 sEMG channels, FlowForce achieves the best sEMG-only results among the evaluated methods and extends these gains to cross-subject and cross-task transfer. Its predictive distributions yield lower CRPS and Energy Score than sEMG-only baselines across all datasets.
\item Per-region analysis reveals that improvements concentrate at palm regions, where forearm muscle activation is more spatially mixed in surface recordings.
\end{itemize}

%% file: sections/2_related.tex
\section{Related Work}

\subsection{sEMG-Based Force Estimation}

Early sEMG force estimation methods mapped hand-crafted time-domain and frequency-domain features to force through linear or shallow regressors~\cite{castellini2009surface}. Matrix factorization was introduced to extract simultaneous and proportional control signals for multiple degrees of freedom from multi-channel sEMG~\cite{jiang2008extracting}. Later work replaced hand-crafted features with learned representations. EMGNet~\cite{zhang2022force} applies a CNN to STFT spectrograms of sEMG for real-time multi-finger force regression, and PiMForce~\cite{pimforce2024} extends this to per-region contact force across the hand by adding camera-based 3D hand pose as an auxiliary input. More recently, ForceBand~\cite{forceband2026} maps wrist sEMG and IMU signals to per-finger force for downstream robot-policy learning. However, all of the above produce deterministic point estimates trained with squared-error or similar losses. Such training targets the conditional mean and discards information about the conditional force distribution. FlowForce instead conditions a stochastic velocity field on sEMG alone, learning the conditional distribution through flow matching.

\subsection{Generative Models as Training Frameworks}

Diffusion models~\cite{ho2020denoising,songscore} and flow matching~\cite{lipmanflow,liuflow,albergo2025stochastic,tong2024improving} learn to transport noise to data along continuous paths. Flow matching~\cite{lipmanflow} permits simulation-free training. Beyond image synthesis, these frameworks have been applied to robot action generation~\cite{chi2025diffusion}, human motion synthesis~\cite{tevethuman}, and time-series forecasting~\cite{rasul2021autoregressive}. In these applications, the generative framework models complex output distributions or produces diverse samples. A separate line of work applies diffusion or flow models to conditional reconstruction or enhancement tasks, such as speech enhancement~\cite{richter2023speech}, MRI reconstruction~\cite{chung2022score}, and image super-resolution~\cite{saharia2022image}. In these tasks, supervision across noise levels can improve output fidelity even when sample diversity is not the primary objective. For fast inference, consistency models learn one-step noise-to-data mappings via distillation or standalone training~\cite{song2023consistency}, while mean-flow approaches jointly train mean and instantaneous velocity fields for single-step generation~\cite{geng2026mean,geng2026improved}. FlowForce applies flow matching to force estimation from sEMG. The conditional mapping from sEMG to force is ambiguous, and flow matching can represent this variability. The mean-flow objective additionally meets real-time inference requirements.

%% file: sections/3_method.tex
\begin{figure*}[t]
\centering
\includegraphics[width=\textwidth]{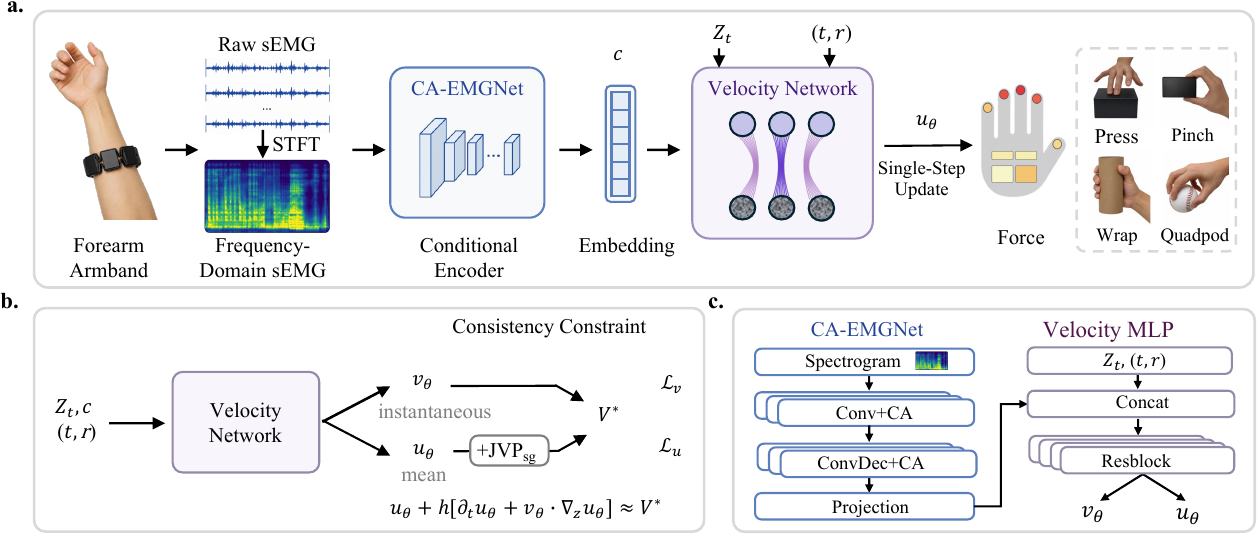}
\caption{Overview of FlowForce. \textbf{(a)}~Conditional force estimation. Raw sEMG is transformed to frequency domain via STFT. CA-EMGNet encodes the spectrogram into a conditioning vector $c$. Given $c$, noisy force $Z_t$, and timesteps $(t,r)$, the velocity network outputs the mean velocity $u_\theta$. With $K=1$, a single mean-velocity update produces the force estimate. \textbf{(b)}~Training for single-step inference. The velocity network jointly outputs the instantaneous velocity $v_\theta$ and mean velocity $u_\theta$, both supervised toward the path-wise target $V^* = \varepsilon - F$. The mean-velocity loss $\mathcal{L}_u$ additionally enforces local consistency through a stop-gradient JVP. \textbf{(c)}~Network architecture. CA-EMGNet processes sEMG spectrograms through convolutional blocks with Coordinate Attention (CA) and projects to the conditioning vector. The velocity MLP concatenates the conditioning, noisy force, and time embeddings, then predicts $v_\theta$ and $u_\theta$ through shared residual blocks.}
\label{fig:method}
\end{figure*}

\section{Method}

FlowForce jointly trains an sEMG encoder and a conditional velocity network to transport Gaussian noise toward the conditional force distribution, with a mean-velocity head providing single-step inference (Figure~\ref{fig:method}).

\subsection{Problem Setting}

Given forearm sEMG recordings $E \in \mathbb{R}^{C \times T_E}$ with $C$ surface channels and $T_E$ temporal samples, we seek to estimate the contact force $F \in \mathbb{R}^{D_f \times T}$ at $D_f$ hand regions over $T$ time frames. The training set $\mathcal{D} = \{(E^{(n)}, F^{(n)})\}_{n=1}^{N}$ pairs each sEMG window with its simultaneously measured ground-truth force. We use sEMG as the sole input at both training and deployment time.
\subsection{Conditional Flow Matching for Force Estimation}

For a training pair $(E,F)$, we sample $\varepsilon\sim\mathcal N(0,I)$ independently of $(E,F)$ and define the linear interpolation path
\begin{equation}
Z_t = (1 - t)\, F + t\, \varepsilon, \qquad t \in [0, 1]
\end{equation}
with $Z_0 = F$ and $Z_1 = \varepsilon$. The path-wise target velocity is $V^* = \varepsilon - F$. We train $v_\theta$ to predict this target from the interpolated force and the sEMG observation.
\begin{equation}
\mathcal{L}_v = \mathbb{E}_{(E,F), \varepsilon, t}\, \big\| v_\theta(Z_t, t \,;\, E) - V^* \big\|^2.
\label{eq:flow_loss}
\end{equation}
\subsection{Mean-Velocity for Single-step Inference}

Integrating the velocity field over $K$ steps multiplies the per-frame cost by $K$, which conflicts with real-time force estimation. We therefore jointly train a mean-velocity head $u_\theta$ that reduces inference to a single forward pass.

The mean-velocity head~\cite{geng2026mean} approximates the average velocity along a trajectory segment. Specifically, let $\phi_s$ denote the trajectory defined by $\mathrm{d}\phi_s/\mathrm{d}s = v_\theta(\phi_s, s; E)$ passing through $Z_t$ at time $t$. For a subinterval $[r,t] \subseteq [0,1]$, the head satisfies
\begin{equation}
u_\theta(Z_t, t, r \,;\, E) \approx \frac{1}{t - r}\int_r^t v_\theta(\phi_s, s \,;\, E) \,\mathrm{d}s
\end{equation}
Computing this integral directly requires solving the ODE. We instead use a local consistency condition~\cite{geng2026improved} obtained by taking the total derivative of the integral definition with respect to $t$.
\begin{equation}
u_\theta + (t-r) \left(\partial_t u_\theta + v_\theta \cdot \nabla_z u_\theta \right) = v_\theta
\label{eq:consistency}
\end{equation}
We train $u_\theta$ toward the same path-wise target $V^*$, incorporating the consistency derivative through a single Jacobian-vector product \cite{geng2026mean}.
\begin{equation}
\mathcal{L}_u = \mathbb{E}_{(E,F), \varepsilon, t, r}\, \big\| u_\theta + (t-r)\, [\partial_t u_\theta + v_\theta \cdot \nabla_z u_\theta]_{\mathrm{sg}} - V^* \big\|^2
\label{eq:u_loss}
\end{equation}
where $[\cdot]_{\mathrm{sg}}$ denotes stop-gradient on the JVP term, applied to stabilize training. The overall objective is $\mathcal{L} = w_u \mathcal{L}_u + w_v \mathcal{L}_v$. We sample $(t,r)$ under a logit-normal time schedule with $0\leq r\leq t\leq 1$. For a fixed proportion of samples, we set $r=t$, which removes the consistency term and lets $u_\theta$ receive direct velocity supervision.

At inference, we apply the mean-velocity update over $K$ uniform intervals from $t{=}1$ to $t{=}0$.
\begin{equation}
Z_{t_{i+1}} \!\leftarrow\! Z_{t_i} - (t_i - t_{i+1})\, u_\theta(Z_{t_i}, t_i, t_{i+1}; E)
\end{equation}
where $1 = t_0 > t_1 > \cdots > t_K = 0$ and $Z_1 \sim \mathcal{N}(0, I)$. In practice we set $K{=}1$, reducing inference to $\hat{F} = Z_1 - u_\theta(Z_1, 1, 0; E)$. Note that inference remains stochastic because each prediction draws a fresh $Z_1$. Repeated draws for the same sEMG observation form the empirical predictive distribution.

\begin{table*}[!t]
\centering
\resizebox{\textwidth}{!}{%
\begin{tabular}{llccccc}
\toprule
Dataset & Method & Additional Input & NRMSE$\downarrow$ & R$^2$(\%)$\uparrow$ & $\Delta$NRMSE$\downarrow$ & $\Delta$R$^2$$\uparrow$ \\
\midrule
\multirow{4}{*}{\shortstack[l]{\textbf{D1} (PiMForce)\\8-ch, 9 regions, 21 subjects}}
& EMGNet (sEMG) & --- & 7.96 & 83.94 & & \\
& PiMForce (sEMG + Angles) & Camera + Pose Est. & 7.57 & 85.48 & & \\
& PiMForce (sEMG + 3D Pose) & Camera + Pose Est. & \underline{7.47} & \underline{85.86} & & \\
& \textbf{FlowForce (sEMG)} & --- & \textbf{7.07}$\pm$0.01 & \textbf{87.31}$\pm$0.02 & \textbf{$-0.40$} & \textbf{+1.45} \\
\midrule
\multirow{2}{*}{\shortstack[l]{\textbf{D2} (SIGGRAPH Asia)\\8-ch, 5 regions, 9 subjects}}
& EMGNet & --- & \underline{3.87} & \underline{85.55} & & \\
& \textbf{FlowForce} & --- & \textbf{3.21}$\pm$0.001 & \textbf{90.07}$\pm$0.01 & \textbf{$-0.66$} & \textbf{+4.52} \\
\midrule
\multirow{2}{*}{\shortstack[l]{\textbf{D3} (Reach \& Grasp)\\64-ch, 8 regions, 10 subjects}}
& EMGNet & --- & \underline{6.58} & \underline{82.92} & & \\
& \textbf{FlowForce} & --- & \textbf{6.00}$\pm$0.004 & \textbf{85.78}$\pm$0.02 & \textbf{$-0.58$} & \textbf{+2.86} \\
\bottomrule
\end{tabular}%
}
\caption{Primary-evaluation results. Using sEMG alone, FlowForce achieves the best NRMSE and R$^2$ among the evaluated methods on all three benchmarks. PiMForce's multimodal variants apply only to D1. All methods use training seed 123, and the $\pm$ values reflect 100 inference seeds from a fixed checkpoint. \underline{Underline} marks the best prior result, and $\Delta$ denotes FlowForce's improvement over it.}
\label{tab:main}
\end{table*}

\subsection{Analysis of Velocity Supervision}
\label{sec:theory}

Direct regression has the population target $\mathbb E[F\mid E]$. FlowForce additionally applies the velocity loss to interpolated states $Z_t$ for $t\in(0,1]$, and the proposition below identifies the associated force target.

\begin{proposition}[Optimal velocity field under population risk]
\label{prop:conditional_mean}
Assume that $\mathbb E\|F\|^2<\infty$ and that $\varepsilon\sim\mathcal N(0,I)$ is independent of $(E,F)$. For every fixed $t\in(0,1]$, the optimal velocity field under the population loss in Eq.~\ref{eq:flow_loss} is
\begin{equation}
\begin{aligned}
v^*(z,t;E)
&=\mathbb{E}[\varepsilon-F\mid Z_t=z,E]\\
&=\frac{z-\mathbb{E}[F\mid Z_t=z,E]}{t}
\end{aligned}
\label{eq:bayes_velocity}
\end{equation}
Thus the corresponding force estimate $\widetilde F_{v^*}(z,t;E)=z-t v^*(z,t;E)$ equals $\mathbb{E}[F\mid Z_t=z,E]$. In particular, $Z_1=\varepsilon$ is conditionally independent of $F$ given $E$, so $\widetilde F_{v^*}(\varepsilon,1;E)=\mathbb{E}[F\mid E]$.
\end{proposition}

At $t=1$, the population-optimal estimate coincides with the direct-regression target. Intermediate-state supervision provides an additional learning signal that may reduce the learned mean error in finite-capacity training. Proposition~\ref{prop:conditional_mean} characterizes the instantaneous velocity $v^*$ at a single timestep. The mean-velocity head $u_\theta(z,1,0;E)$ approximates integrated transport from $z$ to a force sample, so its output varies with each draw of $Z_1$ (Eq.~5).

We decompose the squared-error risk of the stochastic single-sample output $\hat F_\theta(E,\varepsilon)=\varepsilon-u_\theta(\varepsilon,1,0;E)$. Let $\mu^*(E)=\mathbb E[F\mid E]$ and $m_\theta(E)=\mathbb E_\varepsilon[\hat F_\theta\mid E]$. The inference noise is independent of the test target conditional on $E$, so its risk decomposes as
\begin{equation}
\begin{aligned}
\mathbb E\|\hat F_\theta-F\|^2
&={}\underbrace{\mathbb E\|F-\mu^*(E)\|^2}_{\text{irreducible Bayes risk}}\\
&+\underbrace{\mathbb E\|m_\theta(E)-\mu^*(E)\|^2}_{\text{learned mean error}}+\underbrace{\mathbb E\|\hat F_\theta-m_\theta(E)\|^2}_{\text{sampling variance}}
\end{aligned}
\label{eq:stochastic_risk}
\end{equation}
Stochastic inference improves squared-error risk when the reduction in learned mean error exceeds the sampling variance (Eq.~\ref{eq:stochastic_risk}). Supplementary Section~I provides the proof of Proposition~\ref{prop:conditional_mean}, the velocity-loss excess-risk identity, and the derivation of Eq.~\ref{eq:stochastic_risk}.

\subsection{Velocity Network Architecture}

As shown in Figure~\ref{fig:method}c, the velocity network consists of the CA-EMGNet conditioning encoder and the velocity MLP.

\paragraph{CA-EMGNet.} The conditioning encoder builds on EMGNet~\cite{zhang2022force}. It first computes a spectrogram for each sEMG channel via STFT (256-point Hann window, hop 32). A three-block convolutional encoder with Coordinate Attention~\cite{hou2021coordinate} in each block extracts spatial-frequency features. A symmetric three-block convolutional decoder reconstructs the spectrogram resolution, and a final projection MLP maps the output to the conditioning vector $c\in\mathbb{R}^{256}$. We refer to this encoder as CA-EMGNet.

\paragraph{Velocity MLP.} The velocity MLP takes as input the concatenation of the conditioning vector $c$, the flattened noisy force $Z_t$, and sinusoidal embeddings of $t$ and $(t-r)$. A four-block residual trunk with layer normalization processes this input, and two linear heads read out $u_\theta$ and $v_\theta$ respectively.

%% file: sections/4_Experiments.tex
\section{Experiments}

\begin{figure*}[t]
\centering
\includegraphics[width=\textwidth]{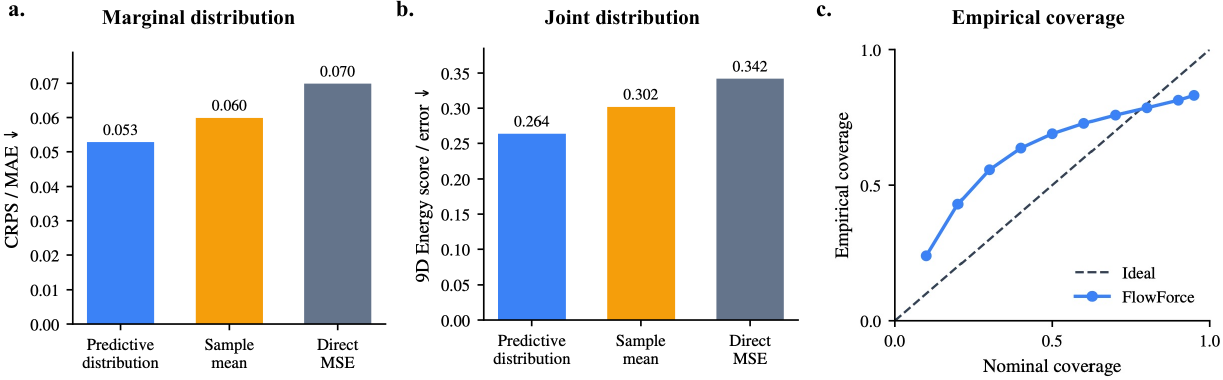}
\caption{Distributional evaluation on D1 using 100 stochastic predictions per input. (a) Marginal distribution. CRPS for the predictive distribution and MAE for the deterministic references. (b) Joint distribution. Energy Score over the nine-region force vector for the predictive distribution and Euclidean error for the deterministic references. Lower is better in (a) and (b). (c) Empirical coverage of central prediction intervals. The dashed diagonal denotes perfect calibration.}
\label{fig:distribution_eval}
\end{figure*}

\subsection{Setup}

\paragraph{Datasets.} We evaluate on three public benchmarks. \textbf{D1} is the PiMForce dataset~\cite{pimforce2024}. It contains synchronized sEMG (8 channels, 2\,kHz) and per-region contact force (9 regions) from 21 subjects performing 22 hand actions across 3 sessions each. \textbf{D2} is the SIGGRAPH Asia 2022 EMG-Force dataset~\cite{zhang2022force}. It provides sEMG and fingertip forces from 9 participants in a VR interaction setting with 5 finger regions and 11 action types. \textbf{D3} is the Reach \& Grasp dataset~\cite{di2025reach}. It provides high-density sEMG (64 channels, 2\,kHz) and tactile-glove force (58 taxels, aggregated to 8 anatomical regions) from 10 participants performing 16 upper-limb tasks. As the tactile glove is uncalibrated, we interpret its monotonic sensor readings as relative contact intensity rather than physical force~\cite{di2025reach}. Some recordings lack resolvable force variation in the evaluation segment, making R$^2$ numerically ill-defined. We retain only recordings with non-degenerate force variance, yielding a fixed benchmark subset of 104 recordings across 13 tasks used for all methods. Supplementary Section~A provides the full dataset details.

\paragraph{Evaluation metrics and protocols.} We report Normalized Root Mean Square Error (NRMSE) and Coefficient of Determination (R$^2$). The primary metrics pool all entries in each test set. D1 and D2 use the official session split, with test sessions satisfying $\text{session\_id} \bmod 3 = 0$. D3 trains on the front 70\% and tests on the non-overlapping back 30\% of all 104 retained recordings. We additionally evaluate cross-subject transfer on D1 and D2, and cross-task transfer on D3. Supplementary Section~B provides the formal definitions.

\paragraph{Baselines.} We compare against EMGNet~\cite{zhang2022force}, an sEMG-only STFT-CNN force decoder, and two PiMForce multimodal configurations~\cite{pimforce2024} that augment EMGNet with joint angles or 3D hand pose from an external camera. The configuration using sEMG and 3D hand pose is the camera-assisted PiMForce baseline on D1. To isolate the contributions of the encoder and the flow-matching objective, we additionally compare against controlled ablation variants sharing the same architecture (Table~\ref{tab:ablation}).

\paragraph{Implementation.} All parameters are trained jointly end-to-end with Adam (lr = $1\times10^{-4}$) for 200 epochs. Batch size is 256 on all datasets. Training takes $\sim$6 hours on a single GPU. All FlowForce results use single-step inference ($K{=}1$) with one noise sample per prediction. From a fixed checkpoint, we repeat inference with 100 inference seeds, compute the metrics independently, and report their mean and standard deviation. Supplementary Section~C provides the detailed settings. 

\begin{table}[t]
\centering
\resizebox{\columnwidth}{!}{%
\begin{tabular}{llcc}
\toprule
Dataset & Method & NRMSE$\downarrow$ & R$^2$(\%)$\uparrow$ \\
\midrule
\multirow{6}{*}{\shortstack[l]{\textbf{D1} (21 folds)}}
& EMGNet (sEMG) & 7.54$\pm$1.07 & 84.19$\pm$4.81 \\
& PiMForce (sEMG + Angles) & 6.88$\pm$1.02 & 87.04$\pm$3.08 \\
& PiMForce (sEMG + 3D Pose) & 7.04$\pm$1.02 & 86.10$\pm$4.68 \\
& FlowForce (sEMG) & 7.25$\pm$1.30 & 85.71$\pm$3.70 \\
& FlowForce (sEMG + 3D Pose) & 6.78$\pm$1.13 & 87.44$\pm$3.09 \\
& \textbf{FlowForce (sEMG + Angles)} & \textbf{6.70$\pm$1.14} & \textbf{87.73$\pm$3.02} \\
\midrule
\multirow{2}{*}{\textbf{D2} (9 folds)}
& EMGNet & 3.67$\pm$0.74 & 85.66$\pm$4.49 \\
& \textbf{FlowForce (sEMG)} & \textbf{3.27}$\pm$0.79 & \textbf{88.72}$\pm$3.72 \\
\bottomrule
\end{tabular}%
}
\caption{Cross-subject transfer with held-subject fine-tuning (mean$\pm$std across subject folds). On D1, FlowForce with joint angles achieves the best R$^2$, outperforming all PiMForce configurations. On D2, FlowForce (sEMG) outperforms EMGNet. FlowForce fold metrics average 100 inference seeds.}
\label{tab:cross_subject}
\end{table}

\subsection{Main Results}

Table~\ref{tab:main} summarizes the primary results. On D1, FlowForce achieves R$^2 = 87.31\%$, improving over camera-assisted PiMForce (R$^2 = 85.86\%$) by +1.45\% without an external camera. On D2, FlowForce reaches R$^2 = 90.07\%$, a +4.52\% improvement over EMGNet. On D3, the pooled R$^2$ is 85.78\%, compared with 82.92\% for EMGNet (+2.86\%). The improvements persist on non-zero force frames ($F>0.01$), where FlowForce reduces MAE over EMGNet by 10.4\%, 20.3\%, and 15.6\% on D1, D2, and D3 respectively (Supplementary Section~F). Across all three datasets, FlowForce achieves the best results among the evaluated sEMG-only methods. The gains are consistent across channel counts (8 to 64), numbers of force regions (5 to 9), and subject populations. Per-action results on D1 are reported in Supplementary Section~D. As the encoder accepts additional input channels without modification, adding 3D hand pose raises R$^2$ on D1 to 89.39\% (Supplementary Section~K).
  
\subsection{Distributional Evaluation}

Beyond point accuracy, we evaluate the predictive distribution by treating the 100 predictions from different inference seeds as an empirical sample on D1. Figure~\ref{fig:distribution_eval}a reports marginal CRPS, while Figure~\ref{fig:distribution_eval}b reports multivariate Energy Score over the nine-region force vector. For deterministic references, these scores reduce to MAE and Euclidean error, respectively.

FlowForce reduces CRPS by 11.77\% over its own sample mean and 24.41\% over the MSE baseline (Figure~\ref{fig:distribution_eval}a). Its Energy Score shows reductions of 12.64\% and 22.92\% over the same references (Figure~\ref{fig:distribution_eval}b). Paired session-level bootstrap 95\% confidence intervals for both differences exclude zero. The comparison against the sample mean is the more demanding test. Both share the same model, so the predictive distribution can improve the proper score only when its dispersion reflects conditional variability that a point estimate discards.

Empirical coverage exceeds the nominal level up to roughly the 75\% interval and falls below it at higher levels (mean absolute coverage error 0.1459, Figure~\ref{fig:distribution_eval}c). The intervals are therefore wider than nominal at lower levels and narrower at higher levels. The predictive distribution thus improves proper scores but is not yet well calibrated. The same ordering holds on D2 and D3 (Supplementary Section~H), and these distributional gains come at no cost to point accuracy (Table~\ref{tab:main}). With the same encoder, FlowForce also obtains lower CRPS than flow matching, a heteroscedastic Gaussian, a mixture density network, and a deep ensemble (Supplementary Section~M).

\begin{table}[t]
\centering
\resizebox{\columnwidth}{!}{%
\begin{tabular}{lcccc}
\toprule
Method & NRMSE$\downarrow$ & R$^2$(\%)$\uparrow$ & $\Delta$NRMSE$\downarrow$ & $\Delta$R$^2$$\uparrow$ \\
\midrule
EMGNet & 5.62$\pm$2.41 & 74.01$\pm$15.24 & & \\
\textbf{FlowForce (sEMG)} & \textbf{5.10}$\pm$2.21 & \textbf{77.99}$\pm$13.80 & \textbf{$-0.52$} & \textbf{+3.98} \\
\bottomrule
\end{tabular}%
}
\caption{Cross-task transfer with held-task fine-tuning on D3 (13 folds). Each fold pretrains on 12 tasks, fine-tunes on the front 70\% of the held-out task, and evaluates on its back 30\%. FlowForce improves EMGNet by 0.52\% NRMSE and 3.98\% R$^2$ (mean$\pm$std across held-task folds).}
\label{tab:cross_task}
\end{table}

\subsection{Cross-Subject Transfer}

We evaluate cross-subject transfer using 21 held-subject folds on D1 and 9 on D2. Each fold excludes one target subject during pretraining, fine-tunes on a designated subset of that subject's data, and evaluates on the remaining data. As shown in Table~\ref{tab:cross_subject}, FlowForce (sEMG only) improves over EMGNet by +1.52\% R$^2$ on D1 and +3.06\% on D2, consistent with the flow-matching objective benefiting cross-subject generalization under the same input modality. On D1, adding joint angles further improves R$^2$ to 87.73\%, outperforming both PiMForce multimodal configurations.

\begin{figure}[t]
\centering
\includegraphics[width=\columnwidth]{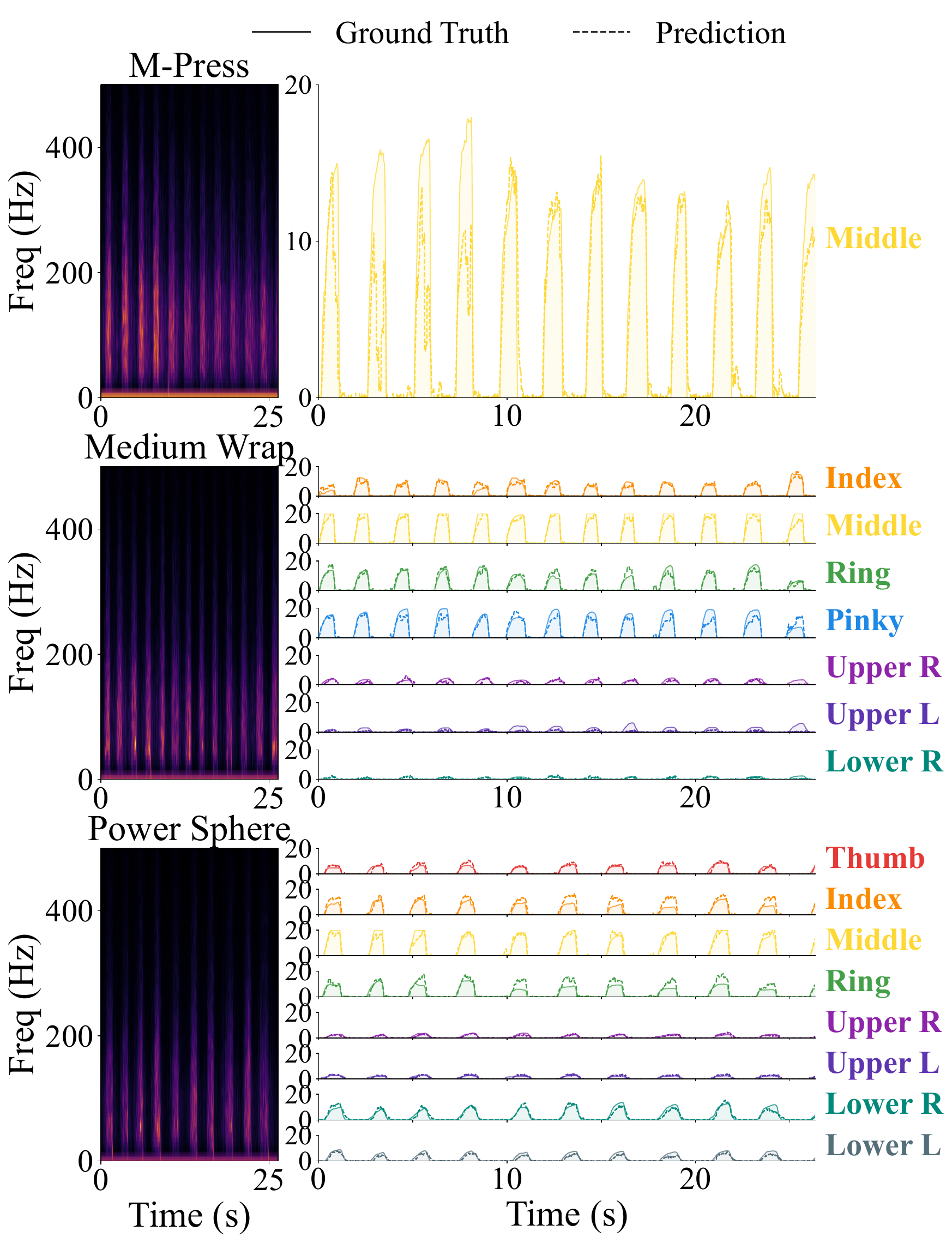}
\caption{Temporal force tracking across D1 actions with 1, 7, and 8 active regions. FlowForce predictions (dashed) track the per-region ground truth (solid). The left panels show the 8-channel-averaged sEMG spectrogram.}
\label{fig:qualitative}
\end{figure}

\subsection{Cross-Task Transfer}
We evaluate cross-task transfer on D3 using 13 held-task folds. Each fold pretrains on 12 tasks, fine-tunes on the front 70\% of the held-out task's retained recordings, and evaluates on the non-overlapping back 30\%. As shown in Table~\ref{tab:cross_task}, FlowForce achieves 77.99\% R$^2$ averaged over 13 folds, improving over EMGNet (74.01\%) by +3.98\%. The fold average differs from the pooled D3 result in Table~\ref{tab:main} because each fold computes R$^2$ on a single task before averaging. Per-task results are in Supplementary Section~E.

\subsection{Qualitative Analysis}

\begin{figure}[t]
\centering
\includegraphics[width=\columnwidth]{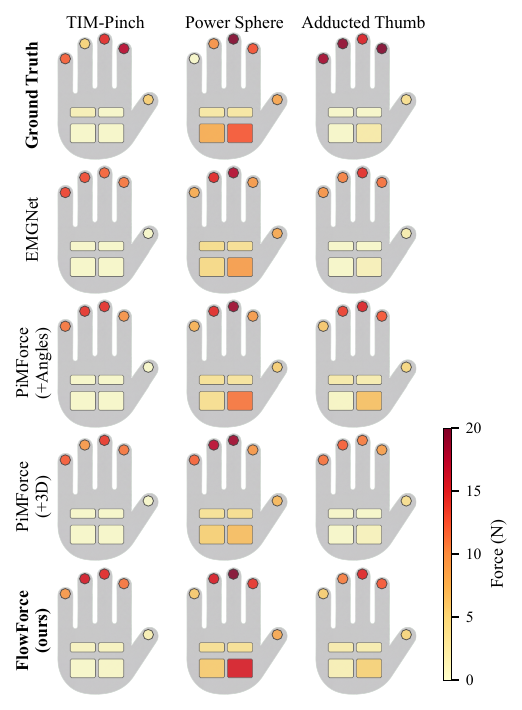}
\caption{Peak-frame force heatmaps on three D1 actions. While all methods recover fingertip forces similarly, FlowForce best matches the ground-truth palm intensities, consistent with the per-region R$^2$ results in Supplementary Section~D.}
\label{fig:per_region_comparison}
\end{figure}
Figure~\ref{fig:qualitative} shows FlowForce predictions on three D1 actions of increasing complexity. For M-Press, a single fingertip activates with clear on/off transitions, and the prediction follows the ground-truth waveform across repeated trials. For Medium Wrap, seven regions activate simultaneously, with fingertip peaks of 15 to 20\,N and palm peaks of 2 to 6\,N. The model resolves both amplitude scales. For Power Sphere, eight regions engage in repeated grasp-release cycles, and the predictions keep a consistent relative ordering across regions. FlowForce thus preserves per-region temporal patterns when co-active regions differ in magnitude. Additional visualizations are in Supplementary Section~J.

\subsection{Per-Region Analysis}

We group the 9 D1 contact regions into fingertips (5 regions) and palm areas (4 regions) and compute per-group R$^2$. FlowForce improves over EMGNet by +3.91\% R$^2$ on fingertips and +8.84\% on palm regions. Over PiMForce (sEMG+3D), the gains are +2.14\% and +4.60\%, respectively. Figure~\ref{fig:per_region_comparison} visualizes peak-frame force heatmaps on three representative actions, showing that FlowForce better recovers palm intensities where baselines underestimate. The full per-region results are provided in Supplementary Section~D.

Palm regions involve coordinated activation of several forearm flexors with overlapping surface territories, whose individual contributions are difficult to separate from sEMG alone~\cite{hug2011can,schieber2004hand}. This spatial mixing produces stronger conditional ambiguity than isolated fingertip actions, where a single muscle often dominates the recorded signal. The concentration of gains at palm regions is consistent with flow matching being more effective under stronger conditional ambiguity. Lower activation rates (5--14\% vs. 11--28\% for fingertips) and smaller force magnitudes may also contribute.

\begin{table}[t]
\centering
\resizebox{\columnwidth}{!}{%
\begin{tabular}{llcc}
\toprule
Encoder & Training Objective & NRMSE$\downarrow$ & R$^2$(\%)$\uparrow$ \\
\midrule
EMGNet & FlowForce & $7.35 \pm 0.01$ & $86.28 \pm 0.02$ \\
CA-EMGNet (ours) & MSE & $7.39$ & $86.14$ \\
CA-EMGNet (ours) & FlowForce & $\mathbf{7.07 \pm 0.01}$ & $\mathbf{87.31 \pm 0.02}$ \\
\bottomrule
\end{tabular}%
}
\caption{Ablations on D1. CA-EMGNet adds 1.03\% R$^2$ within FlowForce. With the encoder and decoder architecture fixed, the FlowForce objective gains 1.17\% over direct MSE. FlowForce values are mean$\pm$std over 100 fixed-checkpoint inference seeds. MSE is deterministic. All rows use training seed 123.}
\label{tab:ablation}
\end{table}

\subsection{Ablation Study}
\label{sec:ablation}

We ablate the encoder and the training objective separately on D1 (Table~\ref{tab:ablation}). Replacing EMGNet with CA-EMGNet under the same flow-matching objective improves R$^2$ from $86.28\%$ to $87.31\%$ (+1.03), showing that the coordinate-attention encoder contributes independently. Holding the encoder, decoder architecture, optimization settings, and training schedule fixed, replacing direct MSE regression with flow matching improves R$^2$ from 86.14\% to 87.31\% (+1.17). Both components contribute, with the training objective accounting for the larger share.
\subsection{Computational Efficiency}

Table~\ref{tab:efficiency} compares inference cost at batch size 1. Latency is measured as the median of 10{,}000 forward passes after 200 warm-up iterations on an NVIDIA RTX 5090 laptop GPU and an Intel i9-14900HX CPU. FlowForce requires 36.4\,M MACs, comparable to EMGNet (29.4\,M). On GPU it runs in 1.08\,ms per frame. On CPU it reaches 0.99\,ms, as the residual-MLP velocity network involves small matrix operations well-suited to batch-size-1 execution. Both are well within the 16\,ms interval between consecutive STFT frames at 62.5\,Hz, leaving ample headroom for real-time operation. PiMForce sEMG+3D requires 18.1\,G MACs for the network forward pass alone and further depends on 3D pose estimation and volumetric feature construction, bringing its end-to-end latency to 20--45\,ms (Supplementary Section~G). FlowForce achieves the best accuracy while maintaining inference cost comparable to EMGNet.

\begin{table}[t]
\centering
\resizebox{\columnwidth}{!}{%
\begin{tabular}{@{}lccccc@{}}
\toprule
Method & R$^2$(\%)\,$\uparrow$ & Params & MACs$\downarrow$ & \makecell{GPU\\Lat.\,$\downarrow$} & \makecell{CPU\\Lat.\,$\downarrow$} \\
\midrule
EMGNet & 83.94 & \textbf{1.26\,M} & \textbf{29.4\,M} & \textbf{0.31\,ms} & \textbf{0.43\,ms} \\
PiMForce (sEMG+3D) & 85.86 & 66.4\,M & 18.1\,G & 5.45\,ms$^\dagger$ & 38.1\,ms$^\dagger$ \\
\textbf{FlowForce (sEMG)} & \textbf{87.31} & 4.76\,M & 36.4\,M & 1.08\,ms & 0.99\,ms \\
\bottomrule
\end{tabular}%
}
\caption{Inference cost comparison (batch size 1). Latency is the median of 10{,}000 forward passes after 200 warm-up iterations. $^\dagger$ Network forward pass only; does not include 3D pose estimation or volumetric feature construction.}
\label{tab:efficiency}
\end{table}

%% file: sections/5_conclusion.tex
\section{Conclusion and Discussion}

We presented FlowForce, a conditional flow-matching framework that estimates hand contact force from sEMG. A jointly trained encoder conditions a velocity field, and a locally consistent mean-velocity head enables single-step inference at 1.08\,ms per forward pass. On three public benchmarks, FlowForce achieves the best sEMG-only results among the evaluated methods, and on D1 it surpasses camera-assisted PiMForce without using 3D hand pose. With target-domain fine-tuning, these gains extend to cross-subject and cross-task transfer, and adding joint angles further improves cross-subject results on D1 over all camera-assisted baselines. The predictive distribution also improves CRPS and Energy Score over deterministic references.

Our offline evaluation does not capture electrode drift, muscle fatigue, or actuator feedback, so closed-loop deployment in prosthesis control, force-aware VR/AR interaction, and robot learning from human demonstrations may require online adaptation. The predictive distribution is not yet calibrated, and post-hoc calibration is a natural direction. Adapting to new users or tasks also remains open, and strategies that exploit the learned conditional distribution to reduce target-domain supervision are a promising next step.

%% file: sections/supplementary.tex
\setcounter{figure}{0}
\renewcommand{\thefigure}{S\arabic{figure}}
\setcounter{table}{0}
\renewcommand{\thetable}{S\arabic{table}}

\section*{Supplementary Material}

This supplement is organized as follows.

\begin{itemize}[leftmargin=*, nosep]
\item \textbf{A. Dataset Details and Preprocessing.} Acquisition hardware, participant demographics, session structure, and signal preprocessing for D1, D2, and D3.
\item \textbf{B. Evaluation Metrics and Protocols.} Formal metric definitions, primary train-test splits, cross-subject transfer, and cross-task transfer.
\item \textbf{C. Training Hyperparameters.} Complete configuration for reproducibility.
\item \textbf{D. Per-Action and Per-Region Analysis.} Action-level and region-level results on D1.
\item \textbf{E. Cross-Subject and Cross-Task Results.} Held-subject transfer tables on D1/D2 and held-task transfer results on D3.
\item \textbf{F. Mean Absolute Error on Active-Force Frames.} MAE evaluated on active-force frames, defined by $F>0.01$.
\item \textbf{G. Computational Efficiency Analysis.} Detailed latency, MACs, parameter count, and per-component analysis for all compared models.
\item \textbf{H. Distributional Evaluation.} Computation of proper scores and prediction-interval coverage, with a sample visualization.
\item \textbf{I. Velocity Supervision Beyond Direct Regression.} Proof of the population-optimal velocity field, the velocity-loss excess-risk identity, and the squared-error risk decomposition.
\item \textbf{J. Qualitative Visualizations.} Temporal force tracking and pressure heatmaps.
\item \textbf{K. Multimodal Input for FlowForce.} FlowForce with joint angles and 3D hand pose on D1.
\item \textbf{L. PiMForce Reproduction Notes.} Alignment with officially released weights.
\item \textbf{M. Probabilistic and Flow-Matching Baselines.} R$^2$ and CRPS of FlowForce against flow matching, a heteroscedastic Gaussian, a mixture density network, and a deep ensemble.
\item \textbf{N. Objective Ablation and Multi-Step Inference.} Removal of velocity and mean-velocity supervision, and the effect of the number of sampling steps.
\item \textbf{O. Training-Seed Robustness.} D1 results over three training seeds and a paired session bootstrap against PiMForce.
\item \textbf{P. Evidence of Conditional Ambiguity.} Force variability across repeated actions with matched sEMG peaks.
\end{itemize}

\subsection*{A. Dataset Details and Preprocessing}

\paragraph{D1 (PiMForce benchmark).} The PiMForce dataset~\cite{pimforce2024} contains synchronized sEMG and hand contact-force recordings from 21 participants (ages 21 to 30). Each participant completed 3 collection sessions, performing 22 distinct hand actions (7 pressing, 5 pinching, and 10 grasping combinations involving different finger groups) with approximately 15 seconds of continuous recording per action. In total, each participant contributed approximately 990 seconds of time-synchronized data.

Surface EMG was recorded using 8 Delsys Trigno wireless sensors (Delsys Inc., USA) placed on the anterior forearm, sampling at 2000\,Hz. The sensors capture activity from the primary finger flexor muscles (flexor digitorum superficialis, flexor digitorum profundus, and flexor pollicis longus). Force was measured using a Morph Sensel trackpad with pressure sensors arranged in a dense array, providing per-region force at 9 contact regions covering all five fingertips and four additional palm/finger zones.

\paragraph{D2 (SIGGRAPH Asia 2022).} The EMG-Force dataset~\cite{zhang2022force} provides synchronized sEMG and fingertip force data from 9 participants in a VR interaction setting. The dataset uses the same Delsys Trigno sensors (8 channels, 2000\,Hz) with a Morph Sensel trackpad (5 finger regions). Eleven hand-object interaction types cover pressing and pinching with various finger combinations. Each participant contributed 3 sessions of 30-second recordings per action.

\paragraph{D3 (Reach \& Grasp).} The Reach \& Grasp dataset~\cite{di2025reach} was collected from 10 healthy right-handed participants (ages 24 to 36) performing 16 upper-limb tasks, spanning 6 single-joint movements and 10 multi-finger grasps, with 10 repetitions per task. Surface EMG was recorded with the Sessantaquattro device (OT-Bioelettronica) using two 32-electrode grids over the forearm flexor and extensor muscles (64 channels, 2000\,Hz). Force was measured with an uncalibrated piezoresistive tactile glove (58 taxels across the palm and five fingers, 100\,Hz)~\cite{di2025reach}, so its readings represent relative contact intensity rather than physical force. Each participant-task pair forms one continuous recording. Two recordings are missing from the public release, leaving 158 recordings.

\paragraph{D3 data-quality screening.} D3 was collected to study whole upper-limb movement, so not every recording carries a contact-force target suitable for force estimation. In some recordings the evaluation segment is identically zero or nearly constant after preprocessing, either because the task involves no object contact or because the tactile signal shows no resolvable temporal variation. Such traces carry no usable force variation, and their R$^2$ denominator becomes zero or numerically negligible. We therefore evaluate on a subset of D3 that excludes these recordings. A recording is retained when its force trace in the evaluation segment, the back 30\% of frames, has non-degenerate variance. Applying the rule once yields 104 recordings across 13 tasks. On all 158 recordings, FlowForce reaches R$^2$ of 83.96\% versus 80.06\% for EMGNet (+3.90\%).

\paragraph{sEMG preprocessing (shared across D1, D2, D3).} For all three datasets, the raw sEMG signal is transformed into a spectrogram via a 256-point Short-Time Fourier Transform with a Hann window. The hop length is 32 for all datasets (yielding a frame rate of 62.5\,Hz at 2\,kHz sampling). The resulting 129-bin spectrogram serves as input to the conditioning encoder. No further filtering or feature extraction is applied to the sEMG signal.

\paragraph{Force preprocessing (D1 and D2).} D1 force values are recorded in physical newtons and normalized by dividing by 8, mapping the functional range to $[0, 2.5]$. D2 force values are pre-normalized by the dataset authors.

\paragraph{Force preprocessing (D3).} As the D3 tactile glove is uncalibrated, a dedicated preprocessing pipeline maps the raw sensor readings to a normalized range consistent with D1. Table~\ref{tab:d3_preprocess} summarizes the five steps.

\begin{table}[ht]
\centering
\resizebox{\columnwidth}{!}{%
\begin{tabular}{@{}clp{5.8cm}@{}}
\toprule
Step & Operation & Description \\
\midrule
1 & Duration alignment & Truncate both EMG and tactile signals to the shorter modality duration (reject if difference $>$ 100\,ms). \\
2 & Baseline subtraction & Subtract per-channel mean of the first 100 samples (1\,s at 100\,Hz, rest posture) from the entire recording. \\
3 & Resampling & Resample from 100\,Hz to 62.5\,Hz via \texttt{resample\_poly}(up=5, down=8) to match the STFT frame rate. \\
4 & Clipping and scaling & Clip to $[0, 4500]$ (99.99th percentile across all recordings), then divide by 1800 to yield $[0, 2.5]$. \\
5 & Region aggregation & Group 58 taxels into 8 anatomical regions (5 fingers + 3 palm zones); take per-region temporal max at each frame. \\
\bottomrule
\end{tabular}%
}
\caption{D3 force preprocessing pipeline.}
\label{tab:d3_preprocess}
\end{table}

The final per-recording output consists of \texttt{emg\_0.npy} (64, $T_\text{raw}$) and \texttt{force\_0.npy} (8, $T_\text{frm}$). EMG is kept at the original 2\,kHz sampling rate. Recordings where all tactile channels are zero after baseline subtraction (e.g., sub-10/WS, a wrist supination task with no object contact) remain in the preprocessed archive but are excluded from the benchmark subset by the validity rule above.

\subsection*{B. Evaluation Metrics and Protocols}

\paragraph{Metrics.} Let $F_i^t$ and $\hat{F}_i^t$ denote the ground-truth and predicted force for region $i$ at time frame $t$, with $I$ regions and $T$ total frames.

Normalized Root Mean Square Error (NRMSE) is defined as
\begin{equation}
\text{NRMSE} = \frac{100}{F_{\max}} \sqrt{ \frac{1}{TI} \sum_{t,i} (F_i^t - \hat{F}_i^t)^2 } \;\; (\%)
\tag{S1}
\end{equation}

Coefficient of Determination (R$^2$) is defined as
\begin{equation}
R^2 = 100 \times \left( 1 - \frac{\sum_{t,i} (F_i^t - \hat{F}_i^t)^2}{\sum_{t,i} (F_i^t - \bar{F}_i)^2} \right)  \quad (\%)
\tag{S2}
\end{equation}
where $\bar{F}_i$ denotes the mean ground-truth force for region $i$ over the entire test set, and $F_{\max} = 2.5$ is the post-normalization force range (shared across all three datasets after preprocessing). Both metrics are computed globally by pooling all predictions across all test sessions, consistent with the protocol of~\cite{pimforce2024}.

\paragraph{D1 and D2 train-test split.} For each of the 21 (D1) or 9 (D2) participants, sessions are numbered 1 to 3 in collection order. The test set consists of every third session (session\_id mod 3 = 0), following the official PiMForce implementation. All participants appear in both train and test.

\paragraph{D3 primary evaluation.} Training uses the front 70\% of frames from all 104 retained recordings, and the primary result pools predictions from the non-overlapping back 30\% of every recording. Let $T$ denote the total number of STFT frames in a recording; the temporal cut is $\lfloor 0.7\,T \rfloor$.

\paragraph{Cross-subject transfer with held-subject fine-tuning.} On D1, for each of the 21 subjects $u \in \{1, \ldots, 21\}$, we pretrain a model on all data from the remaining 20 subjects (60 sessions total), then fine-tune on a subset of subject $u$'s data before evaluating on the remaining data from that subject. On D2, the same protocol is applied with 9 folds (one per participant), where each fold uses data from the remaining 8 participants (24 sessions) for pretraining. Since fine-tuning uses held-subject data, this protocol measures cross-subject transfer with subject-specific adaptation. We report the arithmetic mean and sample standard deviation of the fold metrics for each dataset.

\paragraph{Cross-task transfer with held-task fine-tuning.} For each of the 13 retained tasks $k$, we pretrain a model jointly on all recordings from the other 12 tasks, excluding task $k$ entirely. We then fine-tune the model on the front 70\% of each retained recording from task $k$ and evaluate it on the corresponding non-overlapping back 30\%. Since task $k$ is used during fine-tuning, this protocol measures cross-task transfer with target-task adaptation. We report the arithmetic mean and sample standard deviation across the 13 held-task folds. Three tasks (WS, WE, FroRea) have no recordings satisfying the benchmark validity criterion and are not included in these folds.

Because D3 evaluation uses the temporal back 30\% of each recording, gradual electrode-skin impedance drift or muscle fatigue may introduce a mild distribution shift between training and evaluation segments. We do not isolate either source in this work.

\subsection*{C. Training Hyperparameters}

Table~\ref{tab:hparams} lists the complete training configuration. The reported standard deviations over 100 inference seeds quantify stochastic inference variability from a fixed checkpoint. They do not quantify variability across independent training runs. The main tables use training seed 123, and additional training seeds are reported in Supplementary Section~O. 

\begin{table}[ht]
\centering
\resizebox{\columnwidth}{!}{%
\begin{tabular}{@{}ll@{}}
\toprule
\rule{0pt}{2.4ex}\makecell[c]{Hyperparameter} & \makecell[c]{Value}\rule[-1.0ex]{0pt}{0pt} \\
\midrule
Optimizer & Adam \\
Learning rate & $1 \times 10^{-4}$ \\
Weight decay & $1 \times 10^{-4}$ \\
Batch size & 256 (D1/D2/D3) \\
Epochs & 200 \\
EMA decay & 0.9999 \\
Loss weights ($w_u$, $w_v$) & (1.0, 1.0) \\
Logit-normal ($p_\text{mean}$, $p_\text{std}$) & ($-0.4$, 1.0) \\
Data proportion ($r = t$ fraction) & 0.5 \\
\midrule
\multicolumn{2}{@{}l}{\textit{sEMG augmentation}} \\
\quad Gaussian noise $\sigma$ (relative to RMS) & 0.02 \\
\quad Gain perturbation range & [0.9, 1.1] \\
\quad Baseline drift frequency & 0.5 to 2.0\,Hz \\
\quad Baseline drift amplitude (relative to RMS) & 0.03 \\
\quad Channel dropout $p$ & 0.05 \\
\midrule
Learning rate schedule & Constant \\
Gradient clipping & None \\
Training seed & 123 \\
Hardware & 1$\times$ NVIDIA A100 (40\,GB) \\
Training time & $\sim$6 hours \\
\bottomrule
\end{tabular}%
}
\caption{Training hyperparameters for FlowForce.}
\label{tab:hparams}
\end{table}

\paragraph{Ablation study configuration.} All ablation variants share the same sEMG augmentation, Adam optimizer (lr $= 10^{-4}$), batch size 256, 200-epoch training schedule, and EMA with decay 0.9999. Row 1 uses the original EMGNet encoder with the FlowForce objective. Rows 2 and 3 use the same CA-EMGNet encoder and decoder architecture; Row 2 is trained with standard mean squared error on force predictions, whereas Row 3 is trained with the full FlowForce objective. The optimization settings, training schedule, and all other hyperparameters are identical, so the comparison between Rows 2 and 3 isolates the training objective.

\subsection*{D. Per-Action and Per-Region Analysis}

\begin{figure*}[t]
\centering
\includegraphics[width=\textwidth]{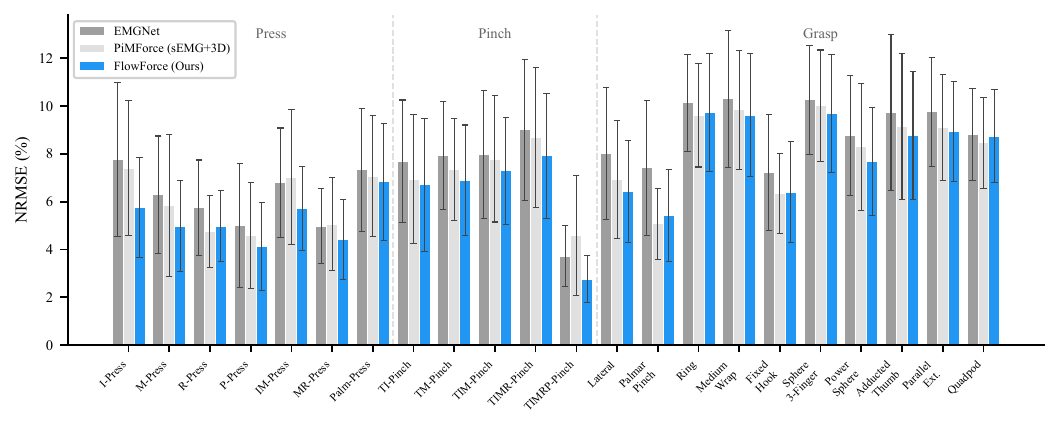}
\caption{Per-action NRMSE on D1. Actions are grouped into Press, Pinch, and Grasp categories. The Press category includes single-finger and multi-finger actions, and the Pinch category includes thumb-involved actions. Error bars denote the standard deviation across 21 test sessions.}
\label{fig:per_action}
\end{figure*}

\paragraph{Per-action results.} Figure~\ref{fig:per_action} reports NRMSE for all 22 D1 actions. FlowForce achieves lower NRMSE than PiMForce (sEMG+3D) on 17 of 22 actions. The largest gains appear on Press and Pinch actions, with category means of 5.26\% versus 5.96\% and 6.32\% versus 7.07\%, respectively. On Grasp actions involving distributed multi-finger contact, FlowForce (8.15\%) is comparable to PiMForce (8.28\%), and both outperform EMGNet (9.04\%). This action-level pattern is distinct from the region-level performance pattern analyzed below.

\paragraph{Per-region results.}

Table~\ref{tab:per_region} reports per-region NRMSE and R$^2$ on D1 for all methods. The first five contact regions are fingertips (Thumb, Index, Middle, Ring, Pinky), and the remaining four are palm regions (ThumbBase, IndexBase, MiddleBase, PinkyBase).

\begin{table}[t]
\centering
\resizebox{\columnwidth}{!}{%
\begin{tabular}{@{}lcccc@{}}
\toprule
Region & EMGNet & \shortstack{PiMForce\\(sEMG+3D)} & \shortstack{MSE\\(CA-EMGNet)} & \shortstack{FlowForce\\(ours)} \\
\midrule
Thumb & 5.12/76.64 & 4.91/78.48 & 4.60/81.17 & \textbf{4.32/83.34} \\
Index & 8.52/85.87 & 8.57/85.69 & 8.34/86.43 & \textbf{7.92/87.78} \\
Middle & 11.11/83.55 & 10.26/85.98 & 10.00/86.68 & \textbf{9.64/87.62} \\
Ring & 12.68/81.08 & 12.08/82.83 & 11.89/83.36 & \textbf{11.26/85.06} \\
Pinky & 11.82/83.65 & \textbf{10.68/86.65} & 11.10/85.59 & 10.73/86.52 \\
\midrule
ThumbBase & 4.06/54.16 & 3.68/62.36 & 3.47/66.37 & \textbf{3.40/67.84} \\
IndexBase & 2.42/63.83 & 2.42/63.76 & 2.27/68.21 & \textbf{2.11/72.42} \\
MiddleBase & 4.43/75.38 & 3.91/80.85 & 3.89/81.04 & \textbf{3.74/82.46} \\
PinkyBase & 2.35/78.71 & 2.16/82.06 & 2.07/83.43 & \textbf{1.99/84.72} \\
\bottomrule
\end{tabular}%
}
\caption{D1 per-region results. Each entry is NRMSE/R$^2$ (\%), with both metrics pooled over all test subjects, actions, and frames for that region. FlowForce reports the mean of metrics computed independently over 100 inference seeds; baselines are deterministic. Bold marks the best pair per row.}
\label{tab:per_region}
\end{table}

\begin{figure*}[t]
\centering
\includegraphics[width=\textwidth]{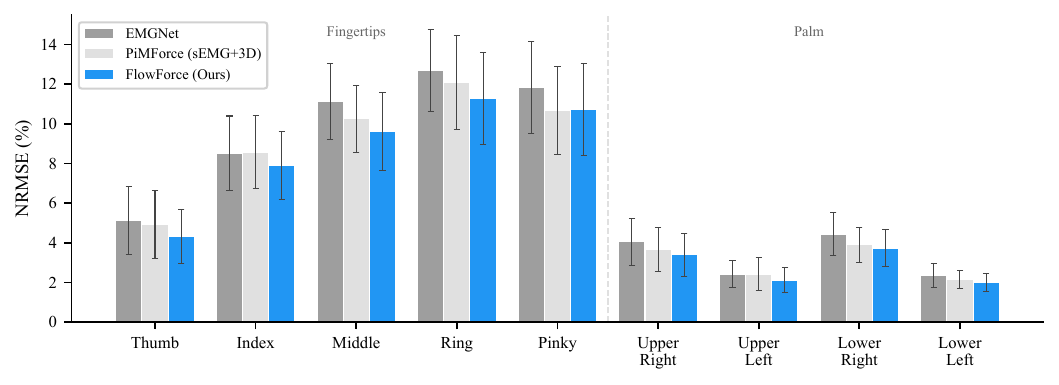}
\caption{Per-region NRMSE on D1. Regions are divided into fingertips (Thumb through Pinky) and palm areas (ThumbBase, IndexBase, MiddleBase, PinkyBase). Error bars denote standard deviation across 21 test sessions. FlowForce achieves the lowest NRMSE on 8 of 9 regions. PiMForce is slightly better on Pinky.}
\label{fig:per_region}
\end{figure*}

FlowForce achieves the best NRMSE/R$^2$ pair on 8 of 9 regions. PiMForce is slightly better on Pinky. Averaging the five fingertip region-level R$^2$ values, FlowForce improves over EMGNet and PiMForce by +3.91\% and +2.14\%, respectively. Averaging the four palm values gives larger gains of +8.84\% and +4.60\%. Figure~\ref{fig:per_region} visualizes the per-region NRMSE values with error bars across test sessions.

Palm regions have lower activation rates (5 to 14\%, versus 11 to 28\% for fingertips) and lower average force magnitudes. Here an active-force frame is defined by $F>0.01$. The main text (Per-Region Analysis) discusses a possible anatomical interpretation alongside these alternative statistical factors.

\subsection*{E. Cross-Subject and Cross-Task Results}

\paragraph{D1 cross-subject transfer results.} Table~\ref{tab:d1_transfer_persubject} reports per-subject transfer R$^2$ on D1 and corresponds to the D1 aggregate results in the main paper's \emph{Cross-Subject Transfer} section. Each fold holds out one subject during pretraining and subsequently fine-tunes on data from that subject.

\begin{table*}[ht]
\centering
\resizebox{\textwidth}{!}{%
\begin{tabular}{@{}lccccccccccc@{}}
\toprule
Method & 1 & 2 & 3 & 4 & 5 & 6 & 7 & 8 & 9 & 10 & 11 \\
\midrule
EMGNet (sEMG) & 81.54 & 84.03 & 82.32 & 91.89 & 88.49 & 82.73 & 77.27 & 76.83 & 71.02 & 86.97 & 83.23 \\
PiMForce (sEMG + Angles) & 85.15 & 86.21 & 85.05 & 92.84 & 89.32 & 86.58 & 82.98 & 83.67 & 78.10 & 88.19 & 87.30 \\
PiMForce (sEMG + 3D Pose) & 86.29 & 85.39 & 84.21 & 92.62 & \textbf{92.37} & 83.40 & 80.83 & 79.57 & 71.86 & 87.25 & 84.26 \\
FlowForce (sEMG) & 85.39 & 83.08 & 85.91 & 92.47 & 90.87 & 85.56 & 82.27 & 80.75 & 76.19 & 87.82 & 85.69 \\
FlowForce (sEMG + 3D Pose) & 87.88 & 85.29 & 87.97 & 92.78 & 91.20 & 87.55 & 84.58 & 80.88 & \textbf{80.09} & \textbf{88.39} & \textbf{87.64} \\
FlowForce (sEMG + Angles) & \textbf{89.47} & \textbf{87.40} & \textbf{88.29} & \textbf{93.62} & 91.72 & \textbf{88.13} & \textbf{84.84} & \textbf{84.16} & 79.80 & 87.52 & 86.83 \\
\midrule
Method & 12 & 13 & 14 & 15 & 16 & 17 & 18 & 19 & 20 & 21 & Mean$\pm$Std \\
\midrule
EMGNet (sEMG) & 86.87 & 86.85 & 86.80 & 86.85 & 85.99 & 87.01 & 89.60 & 85.24 & 80.41 & 85.99 & 84.19$\pm$4.81 \\
PiMForce (sEMG + Angles) & 87.19 & 90.57 & 87.81 & \textbf{88.86} & \textbf{89.15} & 88.91 & 89.87 & 88.30 & 84.09 & 87.76 & 87.04$\pm$3.08 \\
PiMForce (sEMG + 3D Pose) & 89.09 & 89.57 & 87.62 & 88.05 & 87.25 & \textbf{89.18} & 90.24 & \textbf{88.34} & 83.65 & 87.15 & 86.10$\pm$4.68 \\
FlowForce (sEMG) & 89.53 & 88.07 & 87.36 & 85.17 & 86.27 & 85.58 & 88.95 & 84.83 & 80.65 & 87.43 & 85.71$\pm$3.70 \\
FlowForce (sEMG + 3D Pose) & \textbf{89.89} & 90.41 & \textbf{87.92} & 86.51 & 87.64 & 88.74 & 90.66 & 86.02 & \textbf{84.21} & \textbf{90.05} & 87.44$\pm$3.09 \\
FlowForce (sEMG + Angles) & 86.56 & \textbf{91.44} & 87.78 & 85.88 & 88.68 & 88.61 & \textbf{91.48} & 87.30 & 83.68 & 89.17 & \textbf{87.73$\pm$3.02} \\
\bottomrule
\end{tabular}%
}
\caption{Per-subject cross-subject transfer R$^2$(\%) on D1 (21 folds). Each fold excludes one subject during pretraining, fine-tunes on a subset of that subject's data, and evaluates on the disjoint remaining data. The same methods are summarized in the main paper's \emph{Cross-Subject Transfer} section. FlowForce values are means over 100 inference seeds.}
\label{tab:d1_transfer_persubject}
\end{table*}

\paragraph{D2 cross-subject transfer results.} Table~\ref{tab:d2_transfer_persubject} reports per-subject transfer results on D2. Each fold holds out one of the 9 subjects during pretraining and then fine-tunes on data from the held-out subject.

\begin{table*}[ht]
\centering
\resizebox{0.8\textwidth}{!}{%
\begin{tabular}{@{}lcccccccccc@{}}
\toprule
\multirow{2}{*}{\makecell[c]{Method}} & \multicolumn{9}{c}{Subject} & \multirow{2}{*}{\makecell[c]{Mean$\pm$Std}} \\
\cmidrule(lr){2-10}
& 1 & 2 & 3 & 4 & 5 & 6 & 7 & 8 & 9 & \\
\midrule
\multicolumn{11}{@{}l}{\textit{NRMSE(\%)$\downarrow$}} \\
EMGNet & 2.80 & 4.92 & 3.38 & 4.28 & 4.19 & 4.16 & 3.25 & 3.29 & 2.78 & 3.67$\pm$0.74 \\
\textbf{FlowForce} & \textbf{2.43} & \textbf{4.82} & \textbf{3.13} & \textbf{4.04} & \textbf{3.53} & \textbf{3.38} & \textbf{2.80} & \textbf{2.95} & \textbf{2.32} & \textbf{3.27$\pm$0.79} \\
\midrule
\multicolumn{11}{@{}l}{\textit{R$^2$(\%)$\uparrow$}} \\
EMGNet & 93.76 & 84.94 & 84.55 & 82.77 & 84.69 & 83.98 & 91.48 & 86.01 & 78.76 & 85.66$\pm$4.49 \\
\textbf{FlowForce} & \textbf{95.29} & \textbf{85.55} & \textbf{86.75} & \textbf{84.70} & \textbf{89.16} & \textbf{89.42} & \textbf{93.66} & \textbf{88.75} & \textbf{85.20} & \textbf{88.72$\pm$3.72} \\
\bottomrule
\end{tabular}%
}
\caption{Per-subject cross-subject transfer results on D2 (9 folds). Each fold excludes one subject during pretraining, fine-tunes on a subset of that subject's data, and evaluates on the disjoint remaining data.}
\label{tab:d2_transfer_persubject}
\end{table*}

\paragraph{D3 cross-task transfer results.} Table~\ref{tab:d3_pertask} reports the result of each D3 held-task fold. In every fold, the listed task is excluded from pretraining and used only for fine-tuning and evaluation. Tasks are grouped by movement category.

\begin{table}[ht]
\centering
\resizebox{\columnwidth}{!}{%
\begin{tabular}{@{}lcccc@{}}
\toprule
& \multicolumn{2}{c}{EMGNet} & \multicolumn{2}{c}{FlowForce (ours)} \\
\cmidrule(lr){2-3} \cmidrule(lr){4-5}
Task & NRMSE$\downarrow$ & R$^2\!\uparrow$ & NRMSE$\downarrow$ & R$^2\!\uparrow$ \\
\midrule
\multicolumn{5}{@{}l}{\textit{Single-joint movements}} \\
\quad HO & 5.20 & 35.20 & \textbf{4.98} & \textbf{40.60} \\
\quad HC & 9.08 & 87.39 & \textbf{8.55} & \textbf{88.83} \\
\quad WP & 2.49 & 66.36 & \textbf{2.46} & \textbf{67.20} \\
\quad WF & \textbf{0.71} & \textbf{89.24} & 0.76 & 87.53 \\
\midrule
\multicolumn{5}{@{}l}{\textit{Grasping}} \\
\quad Cyl & 6.42 & 84.80 & \textbf{5.77} & \textbf{87.73} \\
\quad Sph & 8.17 & 86.07 & \textbf{6.91} & \textbf{90.06} \\
\quad Trid & 9.02 & 70.80 & \textbf{8.60} & \textbf{73.44} \\
\quad Thumb & 4.83 & 79.01 & \textbf{4.41} & \textbf{82.51} \\
\midrule
\multicolumn{5}{@{}l}{\textit{Reach and grasp}} \\
\quad ReaCyl & 3.79 & 85.81 & \textbf{3.17} & \textbf{90.12} \\
\quad ReaSph & 6.41 & 82.56 & \textbf{5.88} & \textbf{85.31} \\
\quad Pour & 5.46 & 70.98 & \textbf{4.85} & \textbf{77.10} \\
\quad Screw & 5.43 & 60.57 & \textbf{4.62} & \textbf{71.39} \\
\quad EatFruit & 6.06 & 63.38 & \textbf{5.29} & \textbf{72.06} \\
\midrule
\textbf{Mean$\pm$Std} & 5.62$\pm$2.41 & 74.01$\pm$15.24 & \textbf{5.10$\pm$2.21} & \textbf{77.99$\pm$13.80} \\
\bottomrule
\end{tabular}%
}
\caption{Per-fold cross-task transfer results on D3 (NRMSE\% / R$^2$\%). Each target task is excluded during pretraining; the model is then fine-tuned on the front 70\% of that task's retained recordings and evaluated on their back 30\%.}
\label{tab:d3_pertask}
\end{table}

Single-joint movements (HO, HC, WP, WF) involve sparse and stereotyped force patterns. Grasping tasks (Cyl, Sph, Trid, Thumb) involve multi-finger coordination with sustained contact. Reach-and-grasp tasks (ReaCyl, ReaSph, Pour, Screw, EatFruit) combine a reaching phase with near-zero force and a grasping phase with distributed contact.

FlowForce improves over EMGNet on 12 of 13 tasks, with the largest gains on tasks requiring sustained multi-finger contact (Sph +4.0 R$^2$, Screw +10.8 R$^2$, EatFruit +8.7 R$^2$).

\subsection*{F. Mean Absolute Error on Active-Force Frames}

Table~\ref{tab:mae_active} reports MAE on active-force frames, defined by $F>0.01$. The primary metrics remain computed over the full test set.

\begin{table}[ht]
\centering
\resizebox{\columnwidth}{!}{%
\begin{tabular}{llc}
\toprule
Dataset & Method & MAE$\downarrow$ \\
\midrule
\multirow{5}{*}{\shortstack[l]{\textbf{D1} (PiMForce)\\8-ch, 9 regions, 21 subjects}}
& EMGNet (sEMG) & 0.3094 \\
& PiMForce (sEMG + Angles) & 0.2959 \\
& PiMForce (sEMG + 3D Pose) & 0.3000 \\
& MSE baseline (same encoder) & 0.2897 \\
& \textbf{FlowForce (sEMG)} & \textbf{0.2771}$\pm$0.0002 \\
\midrule
\multirow{2}{*}{\shortstack[l]{\textbf{D2} (SIGGRAPH Asia)\\8-ch, 5 regions, 9 subjects}}
& EMGNet & 0.1453 \\
& \textbf{FlowForce (sEMG)} & \textbf{0.1158}$\pm$0.0001 \\
\midrule
\multirow{2}{*}{\shortstack[l]{\textbf{D3} (Reach \& Grasp)\\64-ch, 8 regions, 10 subjects}}
& EMGNet & 0.1732 \\
& \textbf{FlowForce (sEMG)} & \textbf{0.1461}$\pm$0.0001 \\
\bottomrule
\end{tabular}%
}
\caption{MAE on active-force frames ($F>0.01$). FlowForce reports mean$\pm$std over 100 stochastic inference seeds from a fixed checkpoint; baselines are deterministic.}
\label{tab:mae_active}
\end{table}

FlowForce achieves the lowest MAE on all three datasets. On D1, it improves over EMGNet by 10.4\% and over PiMForce sEMG+3D by 7.6\%. On D2 and D3, reductions over EMGNet are 20.3\% and 15.6\%, respectively.

\subsection*{G. Computational Efficiency Analysis}

Table~\ref{tab:supp_efficiency} compares all three architectures under identical input conditions. All measurements use batch size 1. Latency is the median of 10{,}000 forward passes on an NVIDIA RTX 5090 laptop GPU after 200 warm-up iterations. MACs are computed via static profiling (\texttt{thop.profile}).

\begin{table}[ht]
\centering
\resizebox{\columnwidth}{!}{%
\begin{tabular}{@{}lrrr@{}}
\toprule
& \textbf{EMGNet} & \textbf{PiMForce} & \textbf{FlowForce} \\
& & \textbf{(sEMG+3D)} & \textbf{(ours, K=1)} \\
\midrule
Parameters & 1.26\,M & 66.4\,M & 4.76\,M \\
MACs & 29.4\,M & 18.1\,G & 36.4\,M \\
Model size & 4.82\,MB & 253.4\,MB & 18.2\,MB \\
\midrule
Latency (GPU, median) & 0.31\,ms & 5.45\,ms & 1.08\,ms \\
Latency (CPU, median) & 0.43\,ms & 38.1\,ms & 0.99\,ms \\
Throughput (GPU) & 3{,}215\,it/s & 184\,it/s & 905\,it/s \\
\midrule
\multicolumn{4}{@{}l}{\textit{Relative to EMGNet}} \\
\quad MACs & 1.0$\times$ & 615$\times$ & 1.24$\times$ \\
\quad GPU latency & 1.0$\times$ & 17.7$\times$ & 3.5$\times$ \\
\midrule
Additional hardware & None & Camera + 3D pose est. & None \\
R$^2$ (\%)$^\ddagger$ & 83.94 & 85.86 & \textbf{87.31} \\
\bottomrule
\end{tabular}%
}
\caption{Detailed computational comparison of all three architectures under identical input conditions ($B{=}1$, sEMG input $[8, 1248]$). PiMForce (sEMG+3D) additionally takes a volumetric heatmap $[21, 48, 48, 48]$. $^\ddagger$ R$^2$ from the main table (mean metric over 100 independent single-sample inference seeds).}
\label{tab:supp_efficiency}
\end{table}

\paragraph{Per-component analysis.} FlowForce comprises the CA-EMGNet sEMG encoder (2.01\,M params, 81\% of MACs) and a 4-block residual MLP velocity network (2.75\,M params, 7\,M MACs). PiMForce (sEMG+3D) adds a ResNet34-3D (64.1\,M params) to process a volumetric heatmap $[21, 48, 48, 48]$, accounting for 615$\times$ the MAC cost of EMGNet.

\paragraph{Real-time feasibility.} At 1.08\,ms GPU latency per forward pass, FlowForce operates well within the 16\,ms interval between STFT frames at 62.5\,Hz. The 3.5$\times$ latency increase relative to EMGNet reflects the additional MLP forward pass at batch size 1. PiMForce (sEMG+3D) additionally requires image capture, 3D pose estimation (10 to 30\,ms), forward kinematics, and Gaussian voxelization, bringing end-to-end latency to 20 to 45\,ms.

\subsection*{H. Distributional Evaluation}
\label{sec:distribution_eval}

We evaluate the empirical predictive distributions produced by FlowForce on D1, D2, and D3. For each sEMG input, each distribution comprises 100 single-sample predictions obtained with inference seeds 1000 to 1099. We first detail the D1 protocol, which covers 761{,}376 frames and 6{,}852{,}384 force entries, and then report the corresponding D2 and D3 results. We compute marginal Continuous Ranked Probability Score (CRPS) over individual force entries and multivariate Energy Score over the force-region vector at each frame~\cite{gneiting2007strictly}. Given predictive samples $X_1,\ldots,X_M$ and observation $Y$, the empirical scores are
\begin{align}
\widehat{\mathrm{CRPS}} &= \frac{1}{M}\sum_m |X_m-Y|-\frac{1}{2M^2}\sum_{m,n}|X_m-X_n|, \notag\\
\widehat{\mathrm{ES}} &= \frac{1}{M}\sum_m \lVert X_m-Y\rVert_2 \notag\\
&\quad-\frac{1}{2M(M-1)}\sum_{m\ne n}\lVert X_m-X_n\rVert_2 \tag{S3}
\end{align}
Both are proper scoring rules for which lower values are better. Each score accounts for prediction error and sample dispersion. We compute the CRPS pairwise term exactly. For the multivariate Energy Score, we use 10 reproducible random perfect matchings of the 100 samples and average the resulting estimates. For a deterministic forecast, CRPS reduces to mean absolute error (MAE), while Energy Score reduces to Euclidean error. The two deterministic references are the mean of the 100 FlowForce samples and the direct-MSE model with the same CA-EMGNet encoder.

For the D1 Energy Score comparisons reported in the main paper, we first average frame-level scores within each of the 21 test sessions. We then apply a paired bootstrap with 10{,}000 session-level resamples and report the 2.5th and 97.5th percentiles of the paired score difference. Resampling sessions preserves the pairing between methods and avoids treating individual frames as independent experimental units.

For each nominal level $q$, we form a central prediction interval from the empirical quantiles at $(1-q)/2$ and $(1+q)/2$. Empirical coverage is the fraction of observed force entries within this interval. We evaluate ten nominal levels from 10\% to 90\% in increments of 10\%, together with 95\%. The mean absolute coverage error averages the absolute difference between empirical and nominal coverage across these levels. The D1 proper scores and coverage curve appear in the main paper's \emph{Distributional Evaluation} section.

\begin{figure*}[t]
\centering
\includegraphics[width=0.9\textwidth]{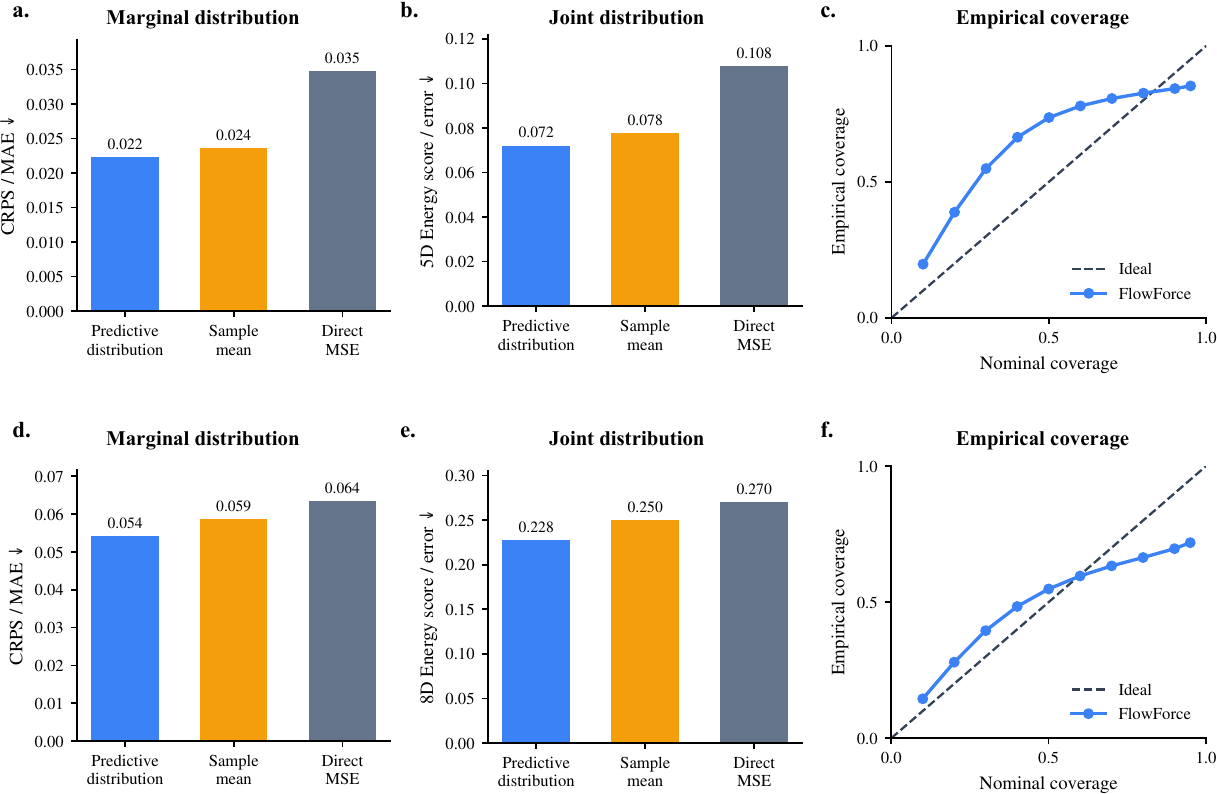}
\caption{Distributional evaluation on D2 (top) and D3 (bottom), complementing the D1 results in the main paper's \emph{Distributional Evaluation} section. Each evaluation uses 100 stochastic predictions per input. (a,d) Marginal CRPS, where the deterministic scores equal MAE. (b,e) Multivariate Energy Score over the five-region D2 and eight-region D3 force vectors, where the deterministic scores equal Euclidean error. Lower is better. (c,f) Empirical coverage of central prediction intervals, where the dashed diagonal denotes perfect calibration.}
\label{fig:distribution_eval_d2_d3}
\end{figure*}

Figure~\ref{fig:distribution_eval_d2_d3} extends the distributional evaluation to D2 and D3 using the same protocol as D1. On D2, FlowForce obtains a CRPS of 0.02236, compared with 0.02368 for its sample mean and 0.03480 for the MSE baseline. Its Energy Score is 0.07209, compared with 0.07757 and 0.10794, respectively. On D3, the corresponding CRPS values are 0.05409, 0.05879, and 0.06352, while the Energy Scores are 0.22787, 0.25016, and 0.27038. On both additional datasets, the predictive distribution achieves the lowest proper scores. The mean absolute coverage error is 0.1500 on D2 and 0.0993 on D3, indicating that the intervals are not yet well calibrated, consistent with the D1 result.

\begin{figure}[t]
\centering
\includegraphics[width=0.9\columnwidth]{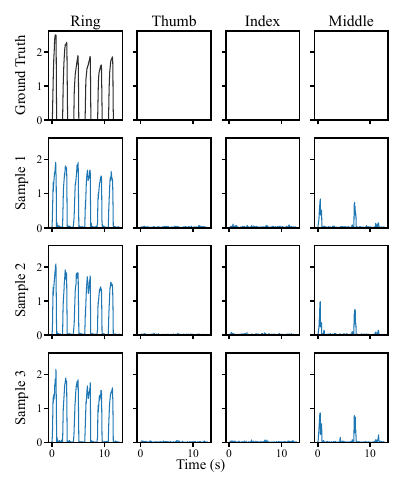}
\caption{Three force predictions sampled independently for the same sEMG input. Onset timing is similar across samples, while peak amplitude varies. This example illustrates sample variability but does not evaluate the predictive distribution.}
\label{fig:distribution_samples}
\end{figure}

Figure~\ref{fig:distribution_samples} provides one qualitative example of the samples used in the distributional evaluation.

\subsection*{I. Velocity Supervision Beyond Direct Regression}
\label{sec:theory_supp}
\setcounter{theorem}{0}

Let $E$ denote the sEMG observation, $F\in\mathbb R^d$ the force, and $\varepsilon\sim\mathcal N(0,I)$ independent of $(E,F)$. We assume only $\mathbb E\|F\|^2<\infty$. In particular, the result allows zero-inflated and heteroscedastic conditional distributions. For fixed $t\in(0,1]$, define $Z_t=(1-t)F+t\varepsilon$, $Y=\varepsilon-F$, and
\[
\mathcal L_t(v)=\mathbb E\|v(Z_t,t;E)-Y\|^2.
\]

The excess-risk identity below expands the proposition in the main paper's \emph{Analysis of Velocity Supervision} section and relates velocity error to force-estimation error.

\begin{proposition}[Velocity-loss excess risk]
\label{prop:supp_conditional_mean}
The optimal velocity field under $\mathcal L_t$ is
\[
v^*(z,t;E)=\mathbb E[Y\mid Z_t=z,E]
=\frac{z-\mathbb E[F\mid Z_t=z,E]}{t}.
\]
For $\widetilde F_v(z,t;E)=z-tv(z,t;E)$, every measurable $v$ with finite loss satisfies
\begin{align}
\mathcal L_t(v)-\mathcal L_t(v^*)
&=\mathbb E\|v(Z_t,t;E)-v^*(Z_t,t;E)\|^2 \notag\\
&=\frac{1}{t^2}\mathbb E\|\widetilde F_v(Z_t,t;E)-\mathbb E[F\mid Z_t,E]\|^2
\tag{S4}
\end{align}
At $t=1$, $\widetilde F_{v^*}(\varepsilon,1;E)=\mathbb E[F\mid E]$.
\end{proposition}

\begin{proof}
Squared-loss projection gives $v^*(Z_t,t;E)=\mathbb E[Y\mid Z_t,E]$ and the first equality in~(S4). Since $Y=(Z_t-F)/t$,
\[
v^*(z,t;E)=\frac{z-\mathbb E[F\mid Z_t=z,E]}{t}.
\]
Consequently, $\widetilde F_{v^*}(Z_t,t;E)=\mathbb E[F\mid Z_t,E]$ and $\widetilde F_v-\widetilde F_{v^*}=-t(v-v^*)$, which yields the second equality. At $t=1$, $Z_1=\varepsilon$ is independent of $F$ conditional on $E$, so $\mathbb E[F\mid Z_1,E]=\mathbb E[F\mid E]$.
\end{proof}

The proposition identifies the population-optimal velocity field. In practice, force prediction uses the mean-velocity head to produce the single-sample prediction
\[
\hat F_\theta(E,\varepsilon)=\varepsilon-u_\theta(\varepsilon,1,0;E).
\]
Let $\mu^*(E)=\mathbb E[F\mid E]$, $m_\theta(E)=\mathbb E_\varepsilon[\hat F_\theta\mid E]$, and
\[
s_\theta^2(E)=\mathbb E_\varepsilon[\|\hat F_\theta-m_\theta(E)\|^2\mid E].
\]
The inference noise is independent of the test target conditional on $E$, so the law of total variance gives
\begin{align}
\mathcal R(\hat F_\theta)
&\triangleq\mathbb E\|\hat F_\theta-F\|^2 \notag\\
&=\mathcal R^*+B_\theta+V_\theta
\tag{S5}
\end{align}
Here $\mathcal R^*=\mathbb E\|F-\mu^*(E)\|^2$ is the irreducible Bayes risk. The term $B_\theta=\mathbb E\|m_\theta(E)-\mu^*(E)\|^2$ is the learned mean error, and $V_\theta=\mathbb E s_\theta^2(E)$ is the sampling variance. Thus stochasticity does not itself reduce squared-error risk. Compared with a deterministic model, FlowForce achieves lower squared-error risk only when the reduction in learned mean error exceeds $V_\theta$. With the encoder, decoder architecture, and training settings fixed, the main paper's \emph{Ablation Study} provides controlled empirical evidence that the FlowForce objective improves squared-error performance over direct MSE regression in this setting.

\subsection*{J. Qualitative Visualizations}

We provide two additional qualitative analyses on D1 (Session 3) to complement the examples in the main paper's \emph{Qualitative Analysis} section.

\begin{figure*}[ht]
\centering
\includegraphics[width=\textwidth]{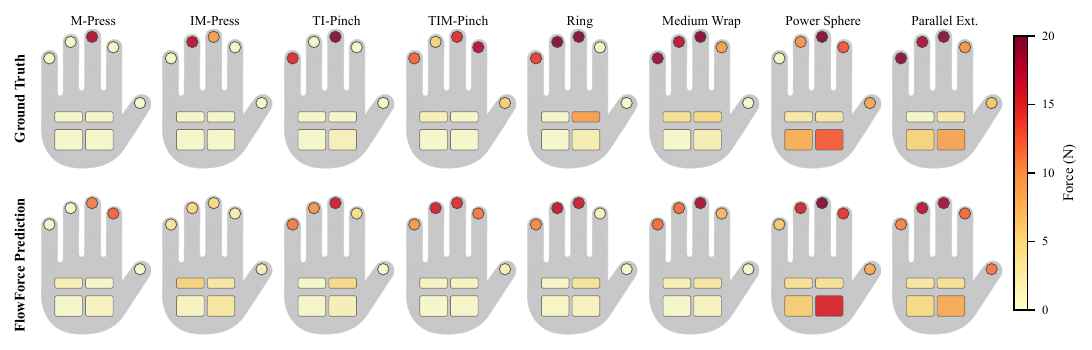}
\caption{Peak-frame pressure distribution for eight D1 actions. The top row shows the ground truth, and the bottom row shows the FlowForce prediction. Each hand diagram shows 5 fingertip regions and 4 palm regions colored by force magnitude.}
\label{fig:heatmap_gallery}
\end{figure*}

\paragraph{Spatial pressure maps.} Figure~\ref{fig:heatmap_gallery} visualizes the peak-frame force distribution across all 9 regions for eight actions.

\begin{figure*}[t]
\centering
\includegraphics[width=0.6\textwidth]{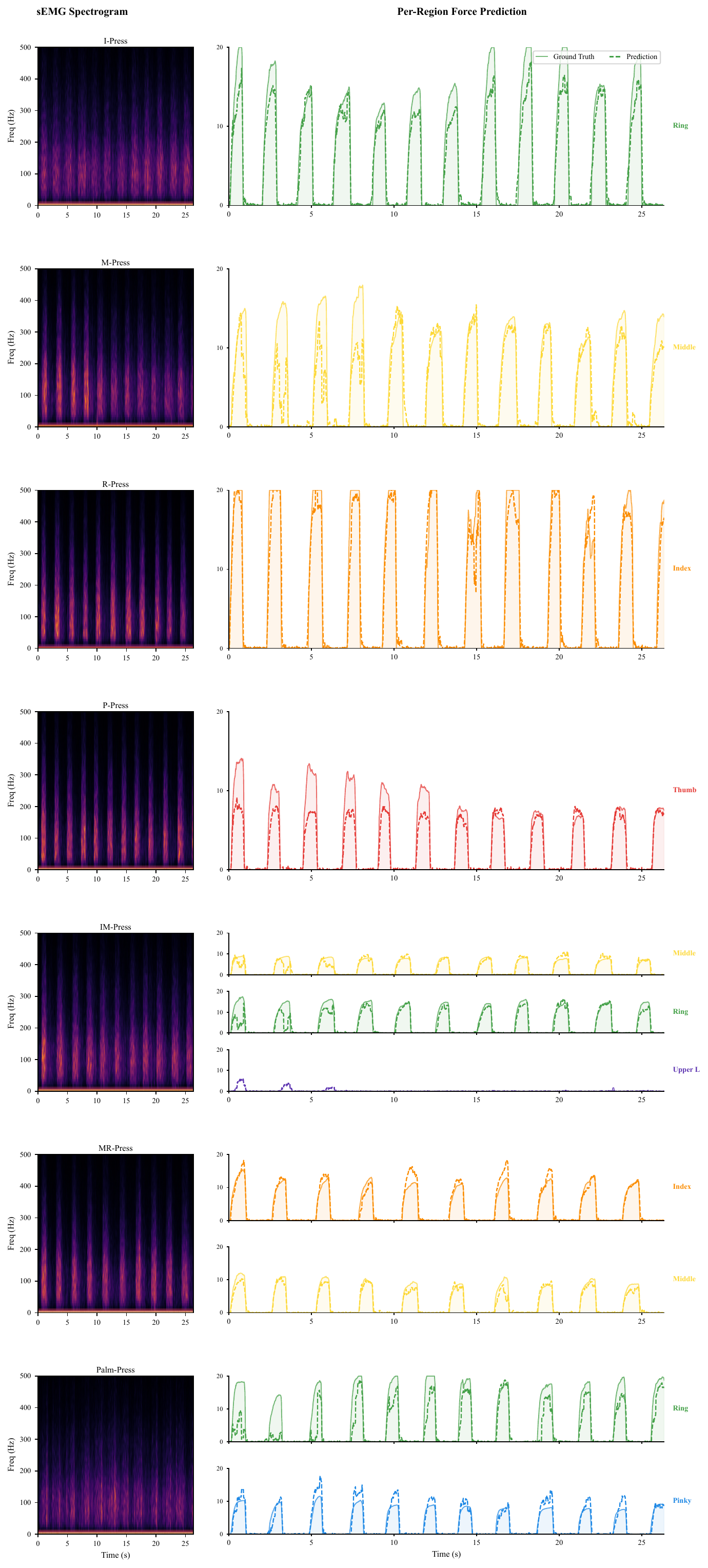}
\caption{Per-action qualitative results for all 7 Press actions on D1 (Session 3). The left column shows the 8-channel-averaged sEMG spectrogram. The right column shows the per-region ground truth (solid) and FlowForce prediction (dashed).}
\label{fig:qualitative_supp_press}
\end{figure*}

\begin{figure*}[t]
\centering
\includegraphics[width=0.8\textwidth]{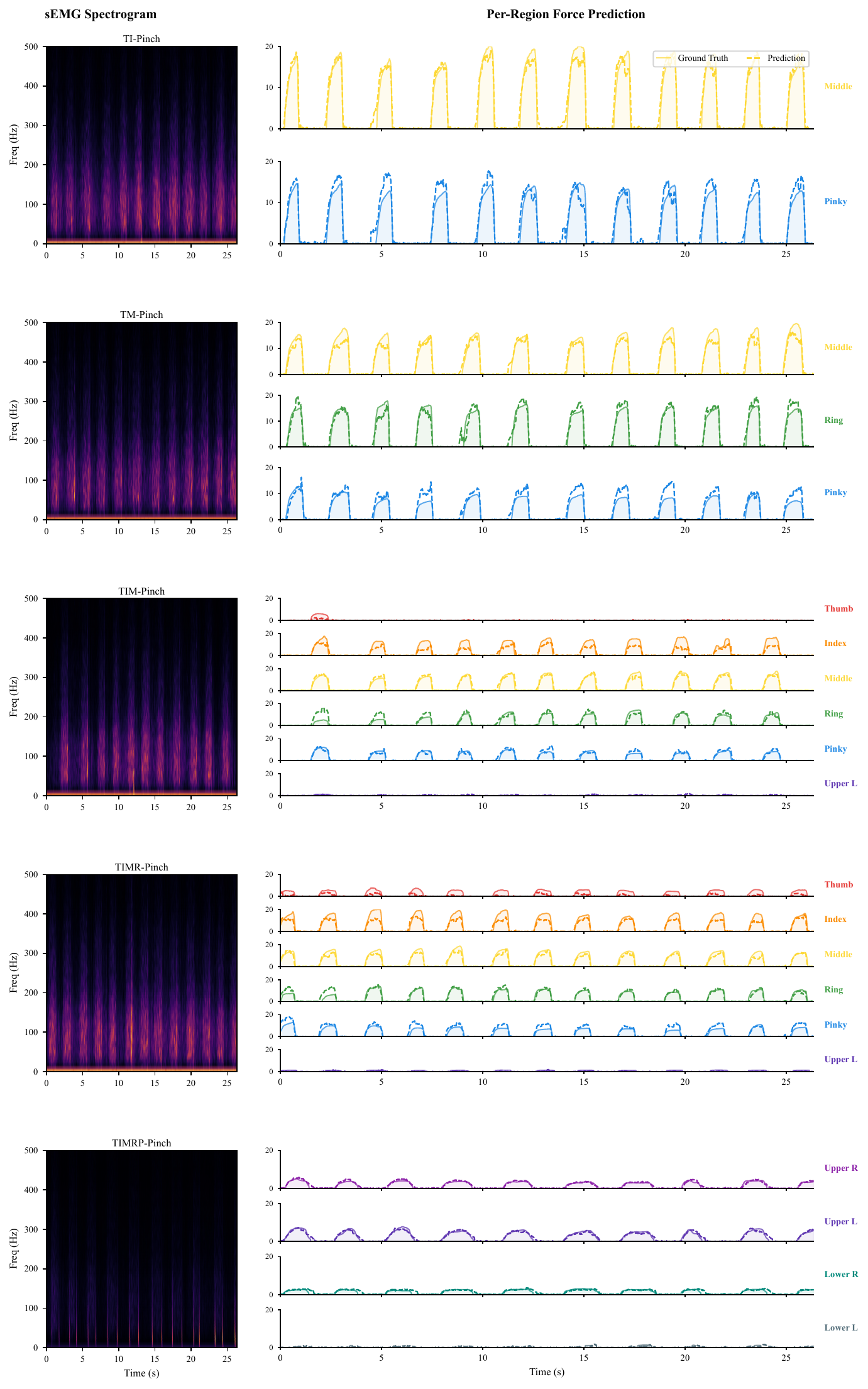}
\caption{Per-action qualitative results for all 5 Pinch actions on D1 (Session 3). Layout follows Figure~\ref{fig:qualitative_supp_press}.}
\label{fig:qualitative_supp_pinch}
\end{figure*}

\begin{figure*}[t]
\centering
\includegraphics[width=0.8\textwidth]{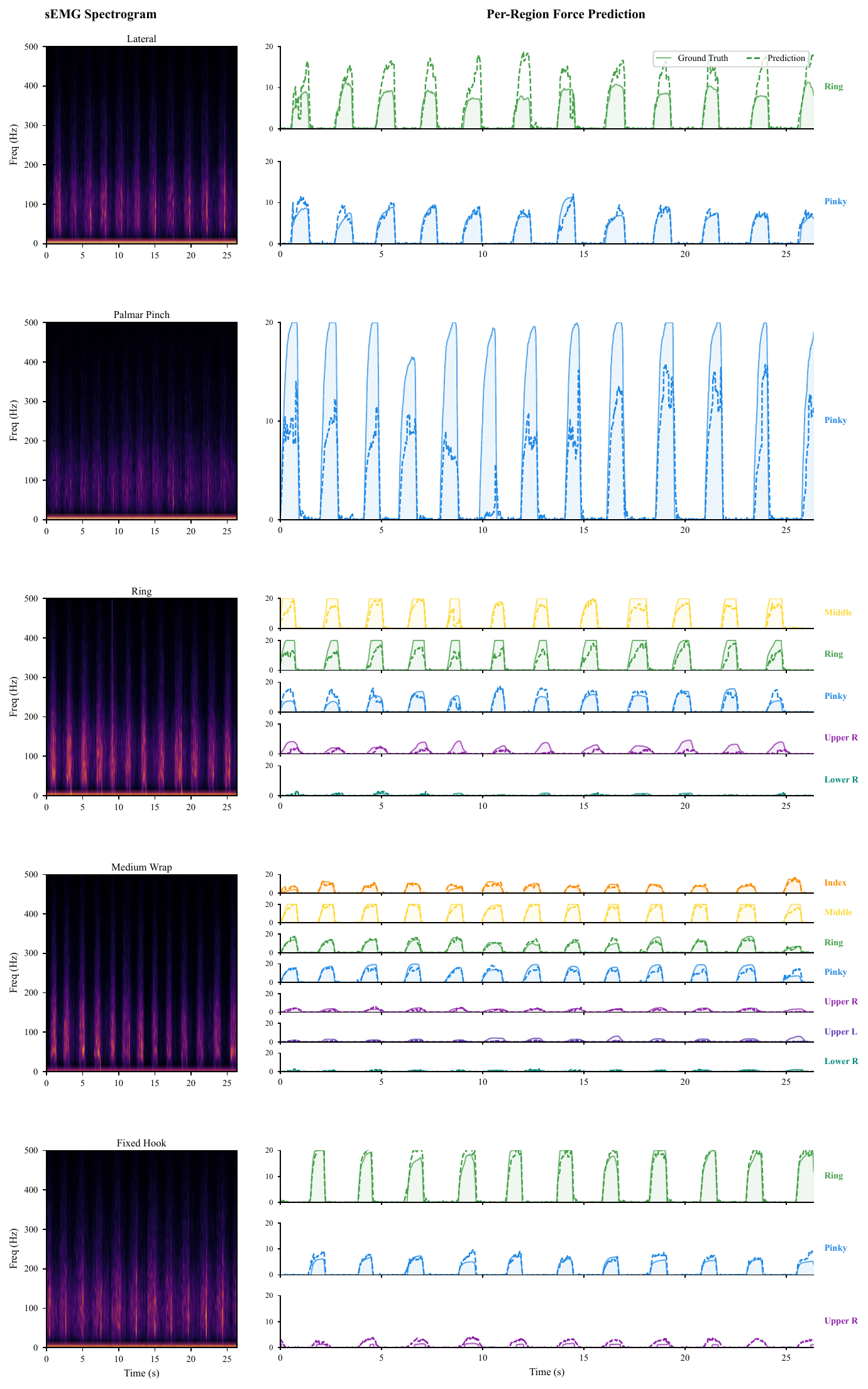}
\caption{Per-action qualitative results for Grasp actions (part 1 of 2) on D1 (Session 3). Layout follows Figure~\ref{fig:qualitative_supp_press}.}
\label{fig:qualitative_supp_grasp1}
\end{figure*}

\begin{figure*}[t]
\centering
\includegraphics[width=0.8\textwidth]{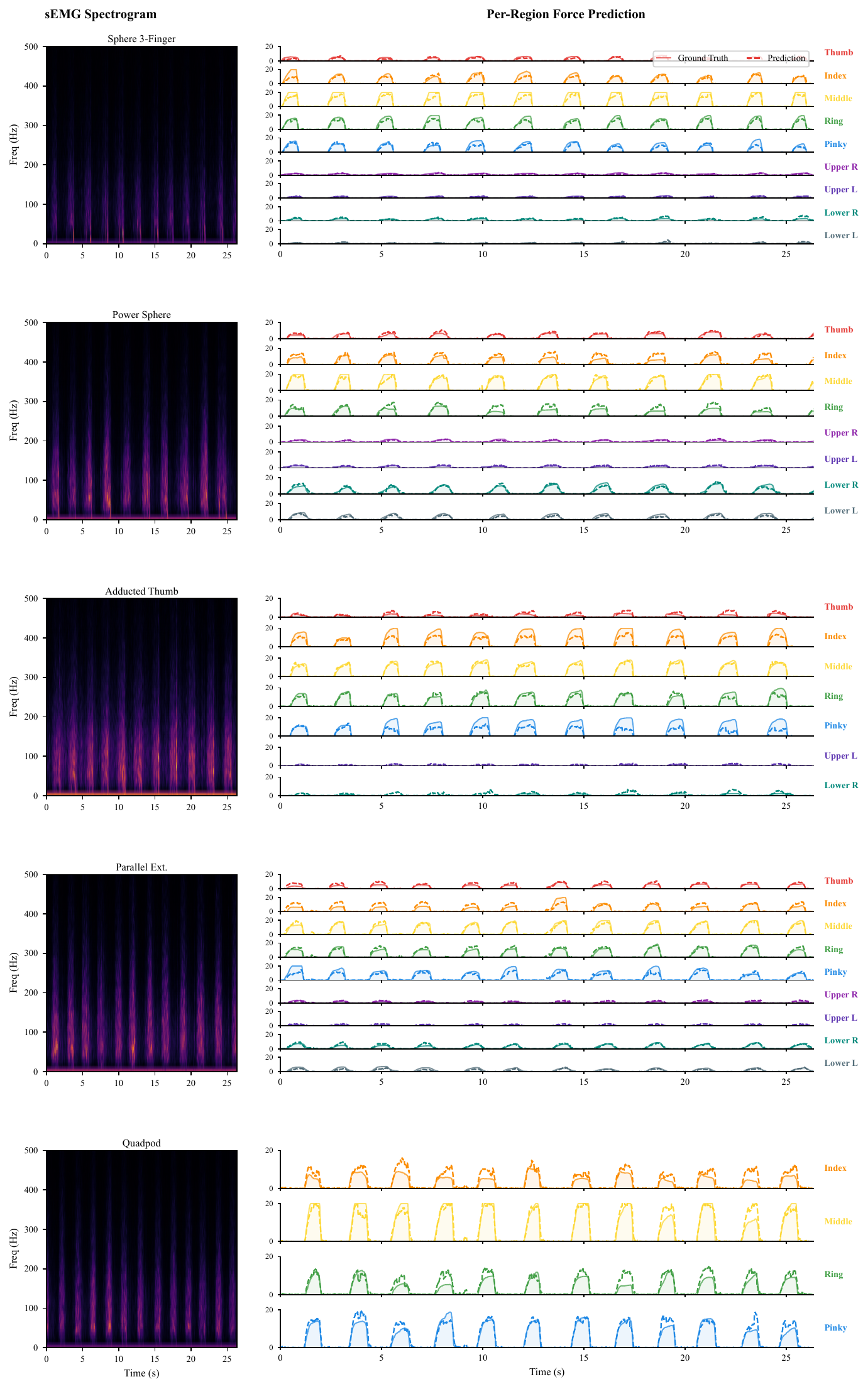}
\caption{Per-action qualitative results for Grasp actions (part 2 of 2) on D1 (Session 3). Layout follows Figure~\ref{fig:qualitative_supp_press}.}
\label{fig:qualitative_supp_grasp2}
\end{figure*}

\paragraph{Temporal force tracking.} Figures~\ref{fig:qualitative_supp_press}, \ref{fig:qualitative_supp_pinch}, \ref{fig:qualitative_supp_grasp1}, and~\ref{fig:qualitative_supp_grasp2} show per-region force predictions for all 22 D1 actions, grouped by category (Press, Pinch, Grasp). Each row presents one action with its sEMG spectrogram (left) alongside per-region force tracking (right, ground truth solid and FlowForce prediction dashed).

\subsection*{K. Multimodal Input for FlowForce}

The FlowForce conditioning encoder accepts arbitrary input channels, so additional modalities can be concatenated to sEMG without architectural changes. We evaluate two multimodal configurations on D1 under the same training protocol as the main experiments.

\begin{table}[ht]
\centering
\resizebox{\columnwidth}{!}{%
\begin{tabular}{@{}lcc@{}}
\toprule
Method & NRMSE(\%)$\downarrow$ & R$^2$(\%)$\uparrow$ \\
\midrule
PiMForce (sEMG + Angles) & 7.57 & 85.48 \\
PiMForce (sEMG + 3D Pose) & 7.47 & 85.86 \\
\midrule
FlowForce (sEMG) & 7.07$\pm$0.005 & 87.31$\pm$0.02 \\
FlowForce (sEMG + 3D Pose) & \textbf{6.47$\pm$0.006} & \textbf{89.39$\pm$0.02} \\
FlowForce (sEMG + Angles) & 6.58$\pm$0.003 & 89.01$\pm$0.01 \\
\bottomrule
\end{tabular}%
}
\caption{D1 results with multimodal inputs. FlowForce reports mean$\pm$std over 100 inference seeds.}
\label{tab:multimodal}
\end{table}

Adding 3D hand pose improves R$^2$ from 87.31\% to 89.39\% (+2.08\%), and adding joint angles yields 89.01\% (+1.70\%). Both multimodal configurations outperform all PiMForce variants under the same evaluation protocol, with 3D pose contributing the larger gain.

\subsection*{L. PiMForce Reproduction Notes}

We reproduce PiMForce using the official codebase and released pretrained weights.\footnote{PiMForce's official code and pretrained weights are obtained at \url{https://www.dropbox.com/scl/fo/m7qye1l3ii6hlwgzlajyv/ADhaUZvH2eDJ3ggmGAlN5k0?rlkey=eyt5gs66uimhiw3dismnylamw&st=rnrefyzz&dl=0}.} Table~\ref{tab:pimforce_repro} summarizes both the official-weight evaluation and our retrained results on D1.

\begin{table}[ht]
\centering
\small
\begin{tabular}{lcccc}
\toprule
\multirow{2}{*}{Configuration} & \multicolumn{2}{c}{Official Weights} & \multicolumn{2}{c}{Retrained} \\
\cmidrule(lr){2-3} \cmidrule(lr){4-5}
 & NRMSE & R$^2$ & NRMSE & R$^2$ \\
\midrule
sEMG-only & 8.07 & 83.49 & 7.96 & 83.94 \\
sEMG+Angles & 7.89 & 84.22 & 7.57 & 85.48 \\
sEMG+3D Pose & 13.12 & 56.33 & 7.47 & 85.86 \\
\bottomrule
\end{tabular}
\caption{PiMForce reproduction on D1.}
\label{tab:pimforce_repro}
\par\smallskip
\end{table}

The retrained sEMG+3D variant (R$^2$ = 85.86\%) serves as the PiMForce baseline in our per-region and per-action comparisons. We use pooled global R$^2$ throughout, consistent with the all-subject training protocol.

\subsection*{M. Probabilistic and Flow-Matching Baselines}

We compare FlowForce with four probabilistic alternatives on D1. All methods use the CA-EMGNet encoder and the D1 training recipe. R$^2$ uses one sample per input. CRPS uses 100 samples per input, and the deep ensemble uses its 3 members. Table~\ref{tab:prob_baselines} reports the results.

\begin{table}[ht]
\centering
\resizebox{\columnwidth}{!}{%
\begin{tabular}{@{}lcc@{}}
\toprule
Method & R$^2$(\%)$\uparrow$ & CRPS$\downarrow$ \\
\midrule
\textbf{FlowForce (K=1)} & \textbf{87.31} & \textbf{0.0528} \\
Flow matching (K=1) & 86.19 & 0.0552 \\
Heteroscedastic Gaussian & 42.75 & 0.0739 \\
Mixture density network & $-$10.67 & 0.1248 \\
Deep ensemble (3 members) & 86.17 & 0.0557 \\
\bottomrule
\end{tabular}%
}
\caption{Probabilistic baselines on D1. All methods share the CA-EMGNet encoder and the D1 training recipe with training seed 123. R$^2$ uses one sample per input and CRPS uses 100 samples per input (3 for the ensemble).}
\label{tab:prob_baselines}
\end{table}

FlowForce achieves the highest single-sample R$^2$ and the lowest CRPS. Single-sample R$^2$ includes the sampling variance in Eq.~(S5), and the CRPS ordering is identical.

\subsection*{N. Objective Ablation and Multi-Step Inference}

\paragraph{Objective ablation.} All variants share the CA-EMGNet encoder and the D1 training recipe, and the flow variants use one sample per input. Table~\ref{tab:objective_ablation} reports the results. We ablate $\mathcal{L}_u$ (Eq.~5) as a whole because, without the consistency term, it reduces to the flow-matching loss of the third row. Removing velocity supervision or mean-velocity supervision lowers R$^2$ by 1.70 or 1.12 points, respectively, so both terms contribute.

\begin{table}[ht]
\centering
\resizebox{\columnwidth}{!}{%
\begin{tabular}{@{}lcc@{}}
\toprule
Variant & NRMSE(\%)$\downarrow$ & R$^2$(\%)$\uparrow$ \\
\midrule
\textbf{FlowForce} & \textbf{7.07} & \textbf{87.31} \\
Without $v$ supervision & 7.53 & 85.61 \\
Without $u$ supervision (flow matching) & 7.38 & 86.19 \\
MSE regression & 7.39 & 86.14 \\
\bottomrule
\end{tabular}%
}
\caption{Objective ablation on D1 with the CA-EMGNet encoder. Flow variants use one sample per input.}
\label{tab:objective_ablation}
\end{table}

\paragraph{Number of sampling steps.} Table~\ref{tab:multistep} compares one-step and ten-step inference for FlowForce and standard flow matching. All rows share the CA-EMGNet encoder. R$^2$ uses one sample per input, CRPS and coverage error use 100 samples per input, and latency follows the protocol of the main paper's \emph{Computational Efficiency} section. FlowForce at $K{=}1$ achieves the highest single-sample R$^2$ at 1.08\,ms. Ten steps improve CRPS and coverage error for both methods at about 12\,ms. The number of steps $K$ therefore offers a latency and calibration trade-off.

\begin{table}[ht]
\centering
\resizebox{\columnwidth}{!}{%
\begin{tabular}{@{}lcccccc@{}}
\toprule
Method & Steps & R$^2$(\%)$\uparrow$ & CRPS$\downarrow$ & \makecell{Coverage\\error$\downarrow$} & \makecell{GPU\\ms$\downarrow$} \\
\midrule
FlowForce & 1 & \textbf{87.31} & 0.0528 & 0.1459 & \textbf{1.08} \\
FlowForce & 10 & 83.75 & 0.0450 & \textbf{0.0432} & 12.24 \\
Flow matching & 1 & 86.19 & 0.0552 & 0.1832 & \textbf{1.08} \\
Flow matching & 10 & 86.72 & \textbf{0.0448} & 0.0705 & 12.15 \\
\bottomrule
\end{tabular}%
}
\caption{One-step and ten-step inference on D1. R$^2$ uses one sample per input, and CRPS and coverage error use 100 samples per input. Coverage error is the mean absolute coverage error.}
\label{tab:multistep}
\end{table}

\subsection*{O. Training-Seed Robustness}

The main-paper tables use training seed 123 for all methods, and the $\pm$ values reflect 100 inference seeds from a fixed checkpoint. We additionally train FlowForce and the MSE baseline on D1 with training seeds 124 and 125. Table~\ref{tab:train_seeds} reports the results. FlowForce exceeds MSE in all three runs.

\begin{table}[ht]
\centering
\resizebox{\columnwidth}{!}{%
\begin{tabular}{@{}lccc@{}}
\toprule
Training seed & FlowForce R$^2$(\%) & MSE R$^2$(\%) & $\Delta$R$^2$ \\
\midrule
123 & 87.31 & 86.14 & +1.17 \\
124 & 86.96 & 86.39 & +0.57 \\
125 & 87.09 & 86.03 & +1.06 \\
\midrule
Mean$\pm$std & 87.12$\pm$0.18 & 86.19$\pm$0.18 & +0.93$\pm$0.32 \\
\bottomrule
\end{tabular}%
}
\caption{D1 results over three training seeds. Both methods use the CA-EMGNet encoder. FlowForce values use one sample per input.}
\label{tab:train_seeds}
\end{table}

For the gain of FlowForce (sEMG) over camera-assisted PiMForce (sEMG+3D), the paired session-level bootstrap 95\% confidence interval of the R$^2$ difference is [0.64, 2.27].

\subsection*{P. Evidence of Conditional Ambiguity}

We examine whether similar sEMG observations in D1 correspond to different force outcomes. For same-subject repetitions of one action whose peak sEMG amplitudes differ by less than 10\%, the peak force differs by a median of 13.4\% across sessions, and by more than 20\% in 38\% of pairs.

A fixed-width Gaussian centered at the FlowForce sample mean represents fluctuation around a common prediction. It scores a CRPS of 0.0569, compared with 0.0528 for FlowForce (7.2\% lower). A heteroscedastic Gaussian scores 0.0739 (Table~\ref{tab:prob_baselines}). The predictive standard deviation of FlowForce also tracks the absolute error, with a Spearman correlation of 0.41.

